%% file: main.tex
\documentclass[10pt,twocolumn,letterpaper]{article}

\usepackage[T1]{fontenc}
\usepackage{times}
\usepackage{graphicx}
\usepackage{amsmath}
\usepackage{amssymb}
\usepackage{booktabs}
\usepackage{microtype}
\usepackage[dvipsnames,table]{xcolor}
\usepackage{tikz}

\usepackage[
  letterpaper,
  textwidth=6.875in,
  textheight=8.875in,
  columnsep=0.3125in,
  top=1.0in,
  headheight=12pt,
  footskip=30pt
]{geometry}
\usepackage[pagebackref,breaklinks,colorlinks]{hyperref}

\definecolor{iccvblue}{rgb}{0.21,0.49,0.74}
\hypersetup{
  linkcolor=iccvblue,
  citecolor=iccvblue,
  urlcolor=iccvblue
}

\newcommand{\ScopeFact}{\textup{\textsc{ScopeFact}-8}}
\newcommand{\ScopeFactFast}{\textup{\textsc{ScopeFact-Fast}}}
\newcommand{\VisualOnly}{\textsc{VisualOnly}-8}
\newcommand{\SAMDual}{\textsc{SAM2Dual}}
\newcommand{\SDA}{\textsc{SDAmodal}}
\newcommand{\pix}{\texttt{pix2gestalt}}

\makeatletter
\g@addto@macro\@maketitle{%
  \noindent\begin{minipage}{\textwidth}
    \centering
    \includegraphics[width=\linewidth,height=2.25in,keepaspectratio]{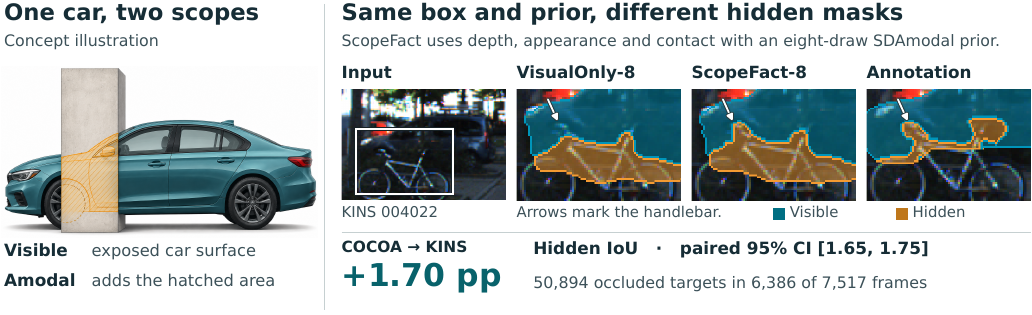}
    \def\@captype{figure}%
    \caption{\textbf{One car, two requested masks.} Left, a conceptual illustration contrasts the visible and complete car. Right, given the same box and prior, \ScopeFact{} recovers bodywork behind a bicycle handlebar that \VisualOnly{} misses. Both extend below the car. We show the KINS example nearest the median positive change. The paired gain covers all occluded targets in transfer.}
    \label{fig:teaser}
  \end{minipage}\par\vspace{6pt}%
}
\makeatother

\begin{document}
\raggedbottom

\title{\textbf{ScopeFact-Amodal: Joint Refinement of\\
Visible and Amodal Masks under Occlusion}}

\input{authors}
\date{}

\maketitle

\input{sections/00_abstract}
\input{sections/01_introduction}
\input{sections/02_related_work}
\input{sections/03_method}
\input{sections/04_experiments}
\input{sections/05_limitations}
\input{sections/06_conclusion}

\clearpage
{\small
\IfFileExists{ieee_fullname.bst}{\bibliographystyle{ieee_fullname}}{\bibliographystyle{ieeetr}}
\bibliography{references}
}

\end{document}

\title{\textbf{ScopeFact-Amodal: Supplementary Material}}

\input{authors}
\date{}

\maketitle

\section{Training and calibration}
\label{sec:s1_impl}
For the exact inputs, training objectives and inference steps see Sec.~\ref{sec:feature_specs}.

\paragraph{Split by image.}
We group all targets from each photo and sort photos by the digest of
\texttt{ScopeFact-Full-v1/\allowbreak{}domain/id} (SHA-256), inserting \texttt{cocoa} or \texttt{kins} and the image ID in decimal.
Of the $N$ photos with visible boxes, the first $\lceil 0.1N\rceil$ form the calibration set.
We fit a development model on the remainder.

COCOA~\cite{zhu2017semantic} has $22{,}163$ annotations on $2{,}500$ training photos.
Of the $22{,}149$ targets with a visible mask, $20{,}009$ on $2{,}250$ photos enter the development fit.
The other $250$ photos contribute $1{,}287$ occluded and $853$ clear targets for calibration ($2{,}140$ in total).

KINS~\cite{qi2019amodal} provides $95{,}455$ visible boxes for $95{,}460$ annotations on $7{,}474$ frames.
We fit on $85{,}843$ targets and calibrate on $9{,}612$ targets in $748$ frames, including $5{,}127$ occluded targets.

\paragraph{Training labels.}
For mask supervision we intersect the visible annotation with the amodal mask.
On KINS this removes $434{,}914$ of $308{,}865{,}656$ visible pixels ($0.141\%$) across $42{,}938$ instances.
Of these, $31{,}083$ lose at most ten pixels.
The projection preserves the hidden region $A\setminus V$.
Prompt boxes, calibration and evaluation use the original annotations.

\paragraph{Optimization.}
With seed 37, we shuffle images and then their targets each epoch, draw one horizontal flip per image with probability $0.5$, and keep the last partial batch.
We use AdamW with batches of eight targets, weight decay $0.01$ and gradient norm clipping at $3$.
The learning rate decays on a cosine schedule to $5\%$ of its initial value.
Each fit exports the final exponential moving average (decay $0.995$).
The full 24-epoch fits take $66{,}456$ steps on COCOA and $286{,}368$ on KINS.

For each model, we select the pair $(\tau_V,\tau_A)$ maximizing the mean of Dual and hidden IoU with ground-truth visible boxes.
The $29\times29$ grid runs from $0.15$ to $0.85$ in steps of $0.025$.
We then refit on all training images, including calibration images, with the thresholds fixed (Table~\ref{tab:s0_hparams}).

\newpage
\begin{table}[!ht]
\centering
\caption{\textbf{Calibration and training cost.} We reuse the visible and amodal thresholds from development. All fits run for 24 epochs except NoDistill-48ep. Time on one A800 excludes feature and prior computation. Parameter counts cover trainable weights.}
\label{tab:s0_hparams}
\footnotesize
\setlength{\tabcolsep}{2.5pt}
\resizebox{\columnwidth}{!}{%
\begin{tabular}{@{}llccrr@{}}
\toprule
\textbf{Train} & \textbf{Model} & \textbf{$\tau_V$} & \textbf{$\tau_A$} & \textbf{Params} & \textbf{Time (s)} \\
\midrule
COCOA & \SAMDual{} & 0.575 & 0.350 & 4.22M & 9,644.50 \\
COCOA & \VisualOnly{} & 0.600 & 0.450 & 0.85M & 11,862.05 \\
COCOA & \ScopeFactFast{} & 0.625 & 0.450 & 0.85M & 18,541.78 \\
COCOA & \ScopeFact{} & 0.625 & 0.475 & 0.85M & 11,972.78 \\
COCOA & \texttt{NoDistill-24ep} & 0.675 & 0.500 & 0.85M & 12,111.92 \\
COCOA & \texttt{NoDistill-48ep} & 0.600 & 0.475 & 0.85M & 23,744.87 \\
\midrule
KINS & \SAMDual{} & 0.700 & 0.475 & 4.22M & 16,666.43 \\
KINS & \VisualOnly{} & 0.600 & 0.400 & 0.85M & 69,885.93 \\
KINS & \ScopeFactFast{} & 0.625 & 0.450 & 0.85M & 80,873.50 \\
KINS & \ScopeFact{} & 0.600 & 0.450 & 0.85M & 66,083.67 \\
\bottomrule
\end{tabular}%
}
\end{table}

\paragraph{Two decoder families.}
Our four-stage FPN has $852{,}596$ trainable parameters and starts at a learning rate of $6\times10^{-4}$.
\VisualOnly{} sees the same region, SAM features and completion prior as \ScopeFact{}.
It zeros depth, appearance and contact channels and uses the three binary mask losses alone.
Their difference therefore includes both the input cues and supervision.

\SAMDual{} freezes the SAM~2.1 Tiny image and prompt encoders~\cite{ravi2024sam2}.
It initializes two outputs from the single-mask token and its hypernetwork and tunes the native mask decoder ($4{,}215{,}109$ parameters) at $10^{-4}$.
It takes a $1024\times1024$ input and adds a mask-quality regression loss of weight $0.1$.

\paragraph{Empty visible masks.}
\SAMDual{} returns empty visible masks on $56/42{,}124$ COCOA proposals, $193/258{,}793$ cross-domain KINS proposals and $1/183{,}004$ in-domain KINS proposals.
All have positive-area boxes.
We retain these predictions when scoring.

\paragraph{Visible pixels and completion.}
On COCOA, PCNet-M~\cite{zhan2020self} with its native ordering omits $30.40\%$ of the pooled SAM visible pixels from the amodal output.
The union control restores these pixels.
This raises amodal IoU while preserving hidden IoU, since $(A\cup V)\setminus V=A\setminus V$.

\onecolumn
\setlength{\intextsep}{8pt}
\setlength{\abovecaptionskip}{6pt}
\section{Sensitivity to image overlap and AP resampling}
\label{sec:s2_sensitivity}

\begin{minipage}[t]{0.477\linewidth}
\noindent\textbf{Which images overlap?}
The frozen detector was trained on COCO~\cite{lin2014coco}.
We found byte-identical copies in \texttt{train2017} for $1{,}175/1{,}323$ COCOA validation images and $1{,}090/1{,}223$ COCOA-cls images~\cite{follmann2019learning}.
The published \SDA{} configuration~\cite{zhan2024sdamodal} also lists COCOA as a validation set.
The checkpoint's selection history and exposure to individual images remain unknown.

\medskip
\noindent\textbf{Which comparisons persist?}
Table~\ref{tab:s1_ap} excludes photos examined in earlier project work (\emph{No history}), \texttt{train2017} matches, or both.
On both COCOA slices disjoint from \texttt{train2017}, \ScopeFact{} has a small hidden IoU lead over \VisualOnly{}.
On COCOA-cls the ordering reverses for the $133$ and $84$ images under these exclusions.
All four paired intervals span zero.
On the $6{,}589$ remaining KINS frames after excluding historical images, Fast still leads the teacher in hidden IoU under both detectors.
\end{minipage}\hfill
\begin{minipage}[t]{0.477\linewidth}
\noindent\textbf{Why report paired AP intervals?}
Over $1{,}000$ unstratified image bootstrap draws, mean COCOA-cls AP for \ScopeFact{} exceeds the COCOeval point by $1.92$~pp for amodal masks and $1.94$~pp for visible masks.
Some canonical points even fall outside their absolute intervals (panel C).

\medskip
A category present in $k$ of $N$ images disappears with probability $(1-k/N)^N$.
If $D$ of $80$ categories disappear and within-class AP stays fixed, the mean can move by at most $100D/80$~pp.
Averaging this bound gives $1.104$~pp.
Within-class reweighting, precision interpolation at discrete recall levels and score ties may explain the remaining shift.
Their contributions are unresolved.

\medskip
Pairing uses the same images and categories in each draw.
For the audited contrasts the mean paired difference still departs from the canonical difference by $0.001$--$0.044$~pp in absolute value.
We report canonical amodal AP and paired intervals in the main paper and visible AP in Table~\ref{tab:s8_visible}.
\end{minipage}

\begin{table}[!ht]
\centering
\caption{\textbf{Sensitivity to image overlap and category resampling.}
A lists scores in method order. B compares \ScopeFact{} to \VisualOnly{} (hidden IoU with 95\% interval), then to \SAMDual{}.
Cond.\ is conditional exposure and Strict is strict reversal. C locates each COCOeval point relative to its absolute percentile interval.}
\label{tab:s1_ap}
\footnotesize
\setlength{\tabcolsep}{3pt}
\resizebox{\linewidth}{!}{%
\begin{tabular}{@{}llccccc@{}}
\toprule
\multicolumn{7}{@{}l}{\textbf{A. Sensitivity by cohort (\%)}} \\
\textbf{Cohort Slice} & \textbf{Photos / GT / matched} & \textbf{Method} & \textbf{Hidden} & \textbf{Dual} & \textbf{Cond.$\downarrow$} & \textbf{Strict} \\
\midrule
COCOA No history & 852 / 7,015 / 3,576 & \ScopeFact{} / \ScopeFactFast{} & \textbf{14.41} / 14.36 & \textbf{40.43} / 40.38 & 32.39 / \textbf{30.49} & 92.31 / \textbf{95.60} \\
COCOA No \texttt{train2017} & 148 / 1,487 / 814 & \ScopeFact{} / \VisualOnly{} & \textbf{18.92} / 18.59 & \textbf{43.36} / 43.35 & \textbf{25.24} / 26.63 & \textbf{100.00} / \textbf{100.00} \\
COCOA Both exclusions & 96 / 767 / 399 & \ScopeFact{} / \VisualOnly{} & \textbf{15.12} / 14.99 & 40.95 / \textbf{41.01} & \textbf{29.82} / 31.28 & \textbf{100.00} / \textbf{100.00} \\
\midrule
COCOA-cls No history & 769 / 1,954 / 1,895 & \ScopeFact{} / \ScopeFactFast{} & \textbf{29.30} / 28.87 & \textbf{84.17} / 84.02 & 33.89 / \textbf{31.98} & 93.02 / \textbf{97.67} \\
COCOA-cls No \texttt{train2017} & 133 / 440 / 427 & \ScopeFact{} / \VisualOnly{} & 35.22 / \textbf{35.39} & \textbf{83.77} / 83.59 & 23.94 / \textbf{23.40} & \textbf{100.00} / \textbf{100.00} \\
COCOA-cls Both exclusions & 84 / 219 / 211 & \ScopeFact{} / \VisualOnly{} & 33.10 / \textbf{33.32} & \textbf{83.53} / 83.41 & 30.97 / \textbf{30.40} & \textbf{100.00} / \textbf{100.00} \\
\midrule
COCOA$\to$KINS No history\ & 6,589 / 76,527 / 59,177 & \ScopeFactFast{} / \ScopeFact{} & \textbf{18.25} / 15.63 & \textbf{55.41} / 55.21 & \textbf{47.42} / 52.52 & \textbf{79.18} / 76.11 \\
KINS$\to$KINS No history\ & 6,589 / 76,527 / 62,953 & \ScopeFactFast{} / \ScopeFact{} & \textbf{36.71} / 36.52 & \textbf{63.67} / 63.61 & \textbf{21.35} / 21.91 & 95.01 / \textbf{96.20} \\
\bottomrule
\end{tabular}}
\par\medskip
\setlength{\tabcolsep}{11pt}
\resizebox{\linewidth}{!}{%
\begin{tabular}{@{}llccccc@{}}
\toprule
\multicolumn{7}{@{}l}{\textbf{B. Paired differences on disjoint slices (vs.\ \VisualOnly{} / vs.\ \SAMDual{}, pp)}} \\
\multicolumn{3}{@{}l}{\textbf{Slice (images)}} & \textbf{$\Delta$ Hidden} & \textbf{$\Delta$ Dual} & \textbf{$\Delta$ Cond.$\downarrow$} & \textbf{$\Delta$ Strict} \\
\midrule
\multicolumn{3}{@{}l}{COCOA No \texttt{train2017} (148)} & $+0.33 [-0.03, 0.70]$ / $+1.66$ & $+0.01$ / $+0.38$ & $-1.56$ / $-4.76$ & 0.00 / $+12.50$ \\
\multicolumn{3}{@{}l}{COCOA Both exclusions (96)} & $+0.13 [-0.37, 0.67]$ / $+1.15$ & $-0.06$ / $+0.18$ & $-1.46$ / $-6.18$ & 0.00 / 0.00 \\
\multicolumn{3}{@{}l}{COCOA-cls No \texttt{train2017} (133)} & $-0.16 [-1.25, 0.79]$ / $+3.53$ & $+0.18$ / $+1.23$ & $+0.43$ / $-3.59$ & 0.00 / $+12.50$ \\
\multicolumn{3}{@{}l}{COCOA-cls Both exclusions (84)} & $-0.23 [-2.10, 1.44]$ / $+3.66$ & $+0.11$ / $+0.91$ & $+0.57$ / $-5.07$ & 0.00 / 0.00 \\
\bottomrule
\end{tabular}}
\par\medskip
\setlength{\tabcolsep}{16pt}
\resizebox{\linewidth}{!}{%
\begin{tabular}{@{}llccccc@{}}
\toprule
\multicolumn{7}{@{}l}{\textbf{C. COCOA-cls canonical AP and absolute percentile intervals over 80 classes (\%)}} \\
\multicolumn{3}{@{}l}{\textbf{Method}} & \textbf{Amodal AP [CI]} & \textbf{Point vs.\ CI} & \textbf{Visible AP [CI]} & \textbf{Point vs.\ CI} \\
\midrule
\multicolumn{3}{@{}l}{\ScopeFact{}} & $49.04 [49.06, 52.88]$ & Outside & $50.01 [49.88, 54.01]$ & Inside \\
\multicolumn{3}{@{}l}{\ScopeFactFast{}} & $48.14 [48.19, 52.07]$ & Outside & $49.56 [49.49, 53.48]$ & Inside \\
\multicolumn{3}{@{}l}{\VisualOnly{}} & $47.82 [47.78, 51.66]$ & Inside & $49.58 [49.49, 53.62]$ & Inside \\
\multicolumn{3}{@{}l}{\SAMDual{}} & $47.34 [47.29, 51.14]$ & Inside & $48.77 [48.88, 52.73]$ & Outside \\
\multicolumn{3}{@{}l}{\pix{}-6-mean} & $33.18 [33.25, 36.69]$ & Outside & $49.41 [49.34, 53.39]$ & Inside \\
\bottomrule
\end{tabular}%
}
\end{table}

\noindent\textbf{Interval convention.}
All 95\% intervals are pointwise, without adjustment for multiple comparisons.
We resample images with all their targets ($10{,}000$ draws for masks, $1{,}000$ for AP).
Paired differences use targets eligible for both methods. Separate conditional means can have different denominators.

\clearpage
\section{KINS transfer with automatic proposals}
\label{sec:s3_kins_p200}

\begin{minipage}[t]{0.477\linewidth}
\noindent\textbf{One frame set, two detectors.}
On the $200$ frames with \pix{} outputs (Table~\ref{tab:s2_kins_p200}), the COCO and KINS detectors match $1{,}834$ and $1{,}981$ objects.
Both proposals and training domain change between panels.

\medskip
\noindent\textbf{Holding the detector fixed.}
In a separate comparison on these frames, we fix COCO boxes, SAM features and applicable priors. Changing to KINS training and calibration raises hidden IoU by $16.34$~pp $[14.56,18.20]$ for \ScopeFact{}, $16.46$~pp $[14.60,18.38]$ for \VisualOnly{} and $13.14$~pp $[11.19,15.32]$ for \SAMDual{}.
\end{minipage}\hfill
\begin{minipage}[t]{0.477\linewidth}
\noindent\textbf{Holding the visible mask fixed at scoring.}
Over $7{,}517$ KINS frames, we score $P_A\setminus G_V$ against the hidden annotation, using true visibility $G_V$ only at scoring.
On $50{,}894$ occluded targets, Fast and the teacher obtain $29.44\%$ and $27.44\%$ in transfer, $42.08\%$ and $41.85\%$ in-domain.
Fast retains higher hidden IoU in both settings.

\medskip
\noindent\textbf{Scoring history.}
After annotation access, preview and final candidate geometry differed, stopping the first run.
The second requested unavailable \pix{} outputs after some full-set AP calculations.
The third limited \pix{} to $200$ frames.
All three used the same 20 prediction releases, annotation hash and final geometry.
\end{minipage}

\begin{table}[!ht]
\centering
\caption{\textbf{KINS \texttt{priority-200} (\%).}
Of $2{,}384$ targets, $1{,}275$ are occluded across $181$ frames. Strict reversal uses $192$ targets in $98$ frames (left) and $239$ in $111$ (right). Cond.\ requires nonzero coverage of true hidden pixels.}
\label{tab:s2_kins_p200}
\footnotesize
\setlength{\tabcolsep}{5.5pt}
\resizebox{\ifdim\width>\linewidth\linewidth\else\width\fi}{!}{%
\begin{tabular}{@{}lrrrrrrrrrr@{}}
\toprule
& \multicolumn{5}{c}{\textbf{COCOA $\rightarrow$ KINS}} & \multicolumn{5}{c}{\textbf{KINS $\rightarrow$ KINS}} \\
\cmidrule(lr){2-6}\cmidrule(l){7-11}
\textbf{Method} & \textbf{Vis.} & \textbf{Amod.} & \textbf{Hid.} & \textbf{Dual} & \textbf{Cond.$\downarrow$ / Strict} & \textbf{Vis.} & \textbf{Amod.} & \textbf{Hid.} & \textbf{Dual} & \textbf{Cond.$\downarrow$ / Strict} \\
\midrule
\pix{} (1st draw) & 54.44 & 40.35 & 13.33 & 47.39 & 32.40 / 0.00 & 58.58 & 42.70 & 13.77 & 50.64 & 34.88 / 0.00 \\
\pix{}-6-mean & 54.44 & 41.53 & 13.95 & 47.98 & 31.82 / 0.00 & 58.58 & 44.12 & 14.71 & 51.35 & 33.84 / 0.00 \\
\pix{}-6-or & 54.44 & 30.84 & 9.97 & 42.64 & 28.40 / 0.00 & 58.58 & 32.50 & 10.62 & 45.54 & 30.34 / 0.00 \\
\texttt{SAM2-SDAmodal-8} & 54.44 & 54.34 & 12.34 & 54.39 & 61.76 / 0.00 & 58.58 & 58.77 & 13.28 & 58.68 & 62.53 / 0.00 \\
\texttt{ScopeFact-pix2gestalt-6} & 54.44 & 38.74 & 15.10 & 46.59 & \textbf{22.77} / \textbf{88.54} & 63.17 & 64.56 & 37.19 & 63.87 & \textbf{20.26} / 95.82 \\
\texttt{VisualOnly-pix2gestalt-6} & 53.53 & 37.40 & 14.02 & 45.47 & 23.99 / 69.79 & 61.79 & 62.52 & 34.19 & 62.15 & 22.96 / 90.79 \\
\SAMDual{} & 52.75 & 53.95 & 20.21 & 53.35 & 46.35 / 61.98 & 63.33 & 65.25 & 37.17 & 64.29 & 25.50 / 91.63 \\
\VisualOnly{} & 55.08 & 55.16 & 15.97 & 55.12 & 52.77 / 77.60 & 63.19 & 64.88 & 36.12 & 64.04 & 24.73 / 92.89 \\
\ScopeFact{} & \textbf{55.39} & 55.51 & 17.88 & 55.45 & 47.67 / 86.98 & \textbf{63.48} & 65.26 & \textbf{38.12} & 64.37 & 21.34 / \textbf{96.23} \\
\ScopeFactFast{} & 55.19 & \textbf{56.31} & \textbf{20.89} & \textbf{55.75} & 43.01 / 86.98 & \textbf{63.48} & \textbf{65.39} & 37.99 & \textbf{64.43} & 21.70 / 94.56 \\
\bottomrule
\end{tabular}%
}
\end{table}

\section{Box-free text queries}
\label{sec:s4_phased}

\begin{minipage}[t]{0.477\linewidth}
\noindent\textbf{Recovering the target mapping.}
The initial scorer (C1) read singleton lists of run-length encoded (RLE) masks as polygons and aligned zero photos.
An independent scoring addendum unwrapped the masks and recovered $1{,}182/1{,}182$ mappings.
All $8{,}274$ original response files stayed byte-identical.
The fixed selection order gives $150$ occluded and $50$ clear photos, each with four requests~\cite{shih2025r2sm}.
\end{minipage}\hfill
\begin{minipage}[t]{0.477\linewidth}
\noindent\textbf{What is paired?}
The three preregistered contrasts compare the COCOA-Full teacher to decoders with the same per-query localization.
Florence-2~\cite{xiao2024florence2} predicts its own box from the Qwen3-VL~\cite{bai2025qwen3vl} phrase and retains Qwen's scope.
Boxes can change with wording.
For each phrasing we subtract the visible answer from the amodal one, then average the two hidden IoUs per photo.
\end{minipage}

\begin{table}[!ht]
\centering
\caption{\textbf{Phase D localization and output coverage (\%).}
Both IoUs use the visible reference box over $800$ queries (missing boxes score zero).
Tight boxes enclose masks. Dashes mark unreported fields. Strict Swing uses seven photos (95\% intervals).}
\label{tab:s3_phased_full}
\footnotesize
\setlength{\tabcolsep}{15pt}
\begin{tabular}{@{}lcccc@{}}
\toprule
\textbf{Pipeline} & \textbf{Scope cov.} & \textbf{Box cov. / IoU} & \textbf{Mask tight-box IoU} & \textbf{Strict Swing (pp)} \\
\midrule
Qwen3-VL + \textsc{ScopeFact} & 100.00 & 99.38 / 68.63 & 69.62 & $+3.89 [0.69, 8.21]$ \\
Qwen3-VL + \SDA{} & 100.00 & 99.38 / 68.63 & 69.49 & $+3.38 [0.48, 7.06]$ \\
Qwen3-VL + SAM2 & 100.00 & 99.38 / 68.63 & 69.86 & $-0.08 [-0.36, 0.08]$ \\
Florence-2 + \textsc{ScopeFact} & 100.00 & 100.00 / 64.64 & 64.90 & $+2.80 [-0.09, 5.83]$ \\
Florence-2 + \SDA{} & 100.00 & 100.00 / 64.64 & 64.67 & $+3.25 [-0.01, 6.96]$ \\
Open-World (native) & 0.00 & 0.00 / 0.00 & 45.61 & $-0.91 [-3.32, 0.29]$ \\
Open-World (fallback) & --- & --- & --- & $-0.93 [-3.31, 0.26]$ \\
Sa2VA-1B & 0.00 & 0.00 / 0.00 & 61.28 & $-0.08 [-0.17, 0.00]$ \\
\bottomrule
\end{tabular}
\end{table}

\clearpage
\begin{minipage}[t]{0.477\linewidth}
\noindent\textbf{Interpreting strict reversal.}
For both candidates, we remove the same boundary pixels ($10\%$ of the SAM mask, rounded up).
We add pixels outside in equal numbers per two-pixel distance bin, on a predicted occluder~\cite{lee2022instaorder} or away from neighboring objects.
Both overlap SAM equally, so methods copying its visible mask must tie and score zero (Table~\ref{tab:s2_kins_p200}).

\medskip
Let $d(M)$ be the IoU difference of $M$ with the two candidates.
Reference signs must differ, with $|d|\geq0.02$ each.
Strict Both requires both predictions to reproduce the respective signs.
Strict Swing in pp is $100\operatorname{sign}(d(G_A))[d(P_A)-d(P_V)]$.
Both text metrics average over phrasings on the same seven photos (Table~\ref{tab:s3_phased_full}).
\end{minipage}\hfill
\begin{minipage}[t]{0.477\linewidth}
\noindent\textbf{What did each interface return?}
Qwen plus SAM returns the visible mask for either scope, with empty masks on the five requests lacking boxes.
All six external contrasts are post-hoc.
Sa2VA-1B~\cite{yuan2025sa2va} emitted mask tokens for $800/800$ requests and $761$ nonempty masks.
It never supplied the requested explicit \texttt{Scope:} field, so all-query scope accuracy is zero.

\medskip
Our single-image Open-World adapter~\cite{ao2025openworld} combines LISA-13B~\cite{lai2024lisa}, GroundingDINO, SAM-H, InstaOrderNet and local FP16 diffusion inpainting.
It returned $639$ native completions.
On $159$ queries completion was missing and on two the LISA mask was absent.
Using the LISA visible mask as fallback on these $161$ requests changed $159$ outputs.
\end{minipage}

\section{Deployment and training controls}
\label{sec:s5_nodistill}

\begin{figure}[!ht]
\centering
\includegraphics[width=0.66\linewidth]{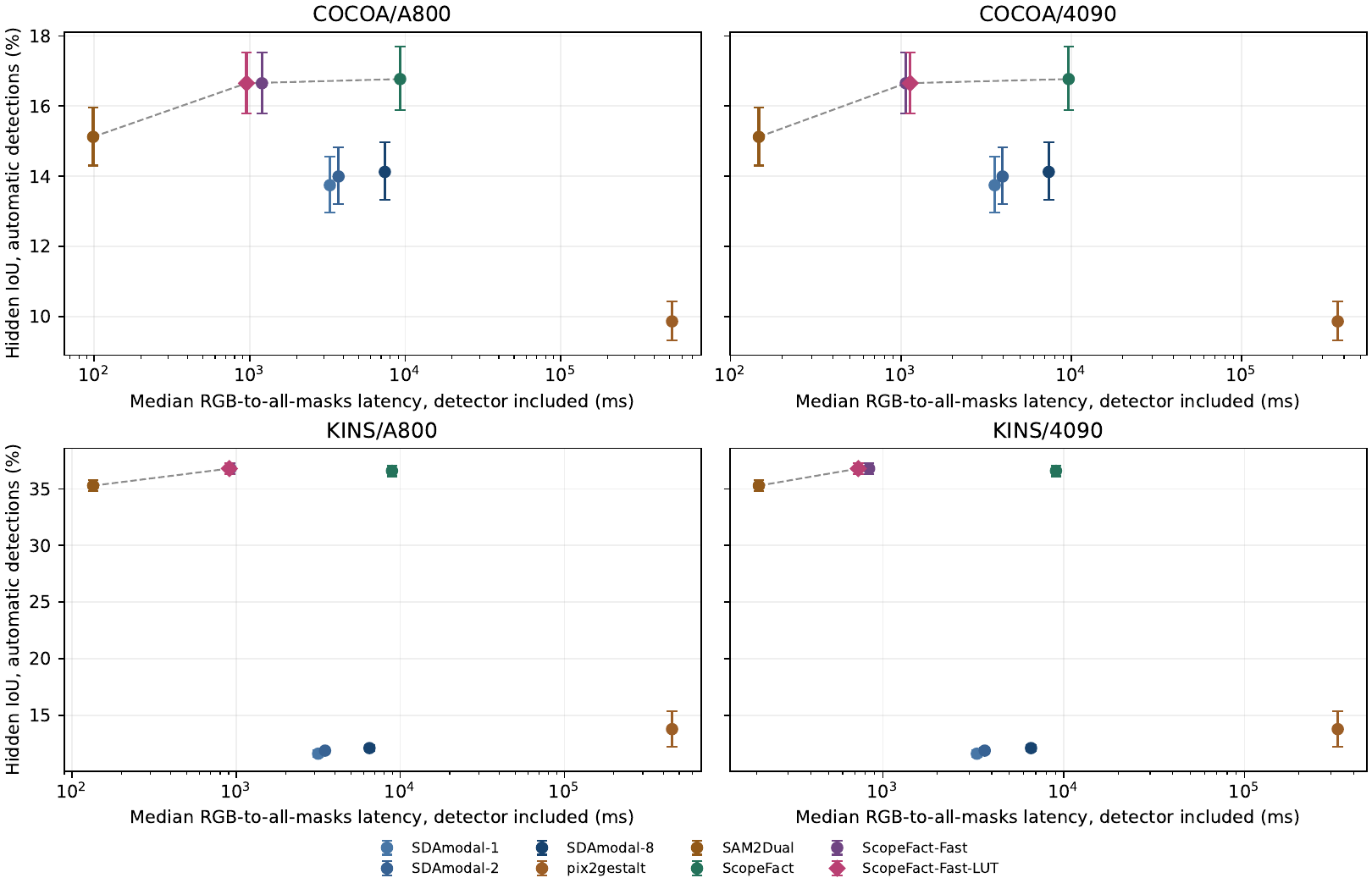}
\caption{\textbf{Latency including detection.}
Hidden IoU on shared automatic proposals vs.\ median RGB-to-all-masks time on $30$ training images (log scale).
KINS panels use KINS weights and images. Separate transfer timings reuse COCOA images.}
\label{fig:s5_auto_pareto}
\end{figure}

\noindent\textbf{Clear-object errors.}
On each clear object we divide the area of each error type by $|G_A\cup P_H|$ before averaging.
A large eight-connected component contains at least four pixels.
A far pixel lies outside the three-pixel Chebyshev band around the amodal contour, on either side.
One component can span both bands (Table~\ref{tab:s4_clean530}).

\begin{table}[!ht]
\centering
\caption{\textbf{Spurious hidden regions on $136$ clear \texttt{clean530} targets.}
Differences are Fast minus \SAMDual{}.
The final column gives per-model pixel shares or, in the last row, target counts. Brackets give 95\% intervals.}
\label{tab:s4_clean530}
\footnotesize
\setlength{\tabcolsep}{12pt}
\resizebox{\ifdim\width>\linewidth\linewidth\else\width\fi}{!}{%
\begin{tabular}{@{}lrrrr@{}}
\toprule
\textbf{Metric} & \textbf{\ScopeFactFast{} (\%)} & \textbf{\SAMDual{} (\%)} & \textbf{Paired $\Delta$ (pp)} & \textbf{Fast / SAM2Dual} \\
\midrule
Total Clear Ext. & $3.01 [1.40, 5.10]$ & $1.54 [0.40, 3.31]$ & $+1.48 [0.64, 2.57]$ & 100.00\% / 100.00\% \\
\texttt{large\_far} & $2.24 [0.83, 4.11]$ & $1.36 [0.32, 3.00]$ & $+0.89 [0.26, 1.76]$ & 92.68\% / 92.95\% \\
\texttt{large\_near} & $0.76 [0.39, 1.22]$ & $0.17 [0.04, 0.34]$ & $+0.58 [0.27, 0.98]$ & 7.18\% / 6.83\% \\
\texttt{small\_far} & $0.0041 [0.0013, 0.0076]$ & $0.0039 [0.0010, 0.0079]$ & $+0.0002 [-0.0027, 0.0031]$ & 0.10\% / 0.18\% \\
\texttt{small\_near} & $0.0062 [0.0027, 0.0105]$ & $0.0014 [0.0002, 0.0032]$ & $+0.0048 [0.0009, 0.0093]$ & 0.04\% / 0.04\% \\
Clear Nonempty & $28.68 [21.28, 36.36]$ & $10.29 [5.43, 15.70]$ & $+18.38 [11.02, 26.02]$ & 39/136 vs.\ 14/136 \\
\bottomrule
\end{tabular}}
\end{table}

\clearpage
\begin{minipage}[t]{0.477\linewidth}
\noindent\textbf{How much error lies far from the contour?}
Far pixels in large components make up $206{,}711/223{,}044$ of Fast's pooled false-hidden pixels ($92.68\%$) and $191{,}683/206{,}229$ for \SAMDual{} ($92.95\%$).
These shares describe each model separately.
The per-target difference for this category is $+0.89$~pp (Table~\ref{tab:s4_clean530}).
Only these two models have a pixel decomposition.
Across all $530$ targets, $321{,}778/14{,}510{,}044$ of Fast's predicted visible pixels lie outside its amodal mask ($2.22\%$).
\end{minipage}\hfill
\begin{minipage}[t]{0.477\linewidth}
\noindent\textbf{What changes during training?}
Fast (Fig.~\ref{fig:s5_auto_pareto}) and its controls use the same student architecture and inputs at inference.
Fast starts from the teacher and matches both its three-state distribution and its FPN features.
The two post-hoc NoDistill controls start from random weights and learn from ground truth alone.
Both keep seed 37 and recalibrate thresholds.
The longer control doubles the step count and extends the cosine schedule.
In all three students, zero contact inputs disable the weak depth-order loss.
Direct occluder supervision remains active.
\end{minipage}

\begin{table}[!ht]
\centering
\caption{\textbf{Training controls with ground-truth visible boxes.}
Within each cohort the first five rows show scores (\%).
Each remaining row subtracts the indicated comparator from the 24- or 48-epoch NoDistill control (pp).
Brackets give pointwise 95\% photo-bootstrap intervals on common eligible targets.
Lower values are better in the last three columns.}
\label{tab:s5_nodistill}
\footnotesize
\setlength{\tabcolsep}{3.3pt}
\renewcommand{\arraystretch}{1.07}
\resizebox{\ifdim\width>\linewidth\linewidth\else\width\fi}{!}{%
\begin{tabular}{@{}lccccc@{}}
\toprule
\textbf{Model / Contrast} & \textbf{Hidden} & \textbf{Dual} & \textbf{Cond.\ Exposure$\downarrow$} & \textbf{Clear False Ext.$\downarrow$} & \textbf{Clear Nonempty$\downarrow$} \\
\midrule
\multicolumn{6}{@{}l}{\textbf{COCOA dev (250 images / 1,287 occ. / 853 clear)}} \\
NoDistill-24ep & $39.79 [38.03, 41.62]$ & $81.45 [80.50, 82.43]$ & $20.71 [18.64, 22.89]$ & $3.89 [3.15, 4.70]$ & $27.08 [24.00, 30.34]$ \\
NoDistill-48ep & $41.12 [39.28, 43.05]$ & $81.73 [80.76, 82.72]$ & $20.47 [18.44, 22.58]$ & $4.14 [3.30, 5.06]$ & $25.91 [23.04, 28.85]$ \\
\ScopeFactFast{} & $39.59 [37.79, 41.48]$ & $81.56 [80.57, 82.56]$ & $19.98 [17.90, 22.14]$ & $4.24 [3.43, 5.14]$ & $30.72 [27.33, 34.35]$ \\
\ScopeFact{} & $49.93 [48.05, 51.88]$ & $83.36 [82.44, 84.30]$ & $18.54 [16.54, 20.65]$ & $2.59 [1.96, 3.29]$ & $20.98 [17.97, 24.16]$ \\
\SAMDual{} & $38.32 [36.35, 40.43]$ & $81.99 [80.97, 83.01]$ & $27.37 [24.95, 29.83]$ & $2.39 [1.78, 3.06]$ & $15.83 [13.38, 18.35]$ \\
\addlinespace[3pt]
24ep $-$ Fast & $+0.20 [-0.60, 0.96]$ & $-0.11 [-0.25, 0.03]$ & $+0.78 [-0.13, 1.71]$ & $-0.35 [-0.81, 0.09]$ & $-3.63 [-6.41, -0.94]$ \\
48ep $-$ Fast & $+1.53 [0.74, 2.32]$ & $+0.17 [0.01, 0.33]$ & $+0.44 [-0.56, 1.42]$ & $-0.10 [-0.62, 0.44]$ & $-4.81 [-7.78, -1.92]$ \\
24ep $-$ \ScopeFact{} & $-10.14 [-11.71, -8.63]$ & $-1.91 [-2.22, -1.62]$ & $+2.61 [1.26, 3.97]$ & $+1.30 [0.72, 1.88]$ & $+6.10 [3.15, 8.99]$ \\
48ep $-$ \ScopeFact{} & $-8.81 [-10.38, -7.30]$ & $-1.63 [-1.96, -1.31]$ & $+1.98 [0.67, 3.30]$ & $+1.55 [0.96, 2.17]$ & $+4.92 [2.13, 7.59]$ \\
24ep $-$ \SAMDual{} & $+1.47 [0.36, 2.57]$ & $-0.54 [-0.91, -0.17]$ & $-5.83 [-7.55, -4.07]$ & $+1.51 [0.76, 2.25]$ & $+11.25 [8.46, 14.02]$ \\
48ep $-$ \SAMDual{} & $+2.80 [1.72, 3.88]$ & $-0.26 [-0.61, 0.09]$ & $-6.33 [-7.96, -4.69]$ & $+1.75 [0.96, 2.57]$ & $+10.08 [7.18, 13.00]$ \\
\midrule
\multicolumn{6}{@{}l}{\textbf{Historical \texttt{clean530} (530 images / 394 occ. / 136 clear)}} \\
NoDistill-24ep & $44.31 [41.45, 47.05]$ & $78.70 [77.29, 80.10]$ & $19.97 [16.96, 23.06]$ & $3.87 [1.98, 6.27]$ & $22.79 [15.91, 29.80]$ \\
NoDistill-48ep & $44.84 [42.10, 47.58]$ & $79.13 [77.71, 80.53]$ & $19.92 [17.01, 22.94]$ & $2.88 [1.49, 4.81]$ & $23.53 [16.54, 30.60]$ \\
\ScopeFactFast{} & $44.96 [42.16, 47.78]$ & $79.16 [77.76, 80.53]$ & $19.55 [16.66, 22.57]$ & $3.01 [1.40, 5.10]$ & $28.68 [21.28, 36.36]$ \\
\ScopeFact{} & $44.46 [41.67, 47.23]$ & $78.68 [77.23, 80.09]$ & $18.40 [15.60, 21.27]$ & $3.44 [1.49, 5.97]$ & $22.06 [15.32, 29.20]$ \\
\SAMDual{} & $44.42 [41.48, 47.36]$ & $79.83 [78.51, 81.14]$ & $22.12 [19.03, 25.38]$ & $1.54 [0.40, 3.31]$ & $10.29 [5.43, 15.70]$ \\
\addlinespace[3pt]
24ep $-$ Fast & $-0.65 [-1.71, 0.39]$ & $-0.45 [-0.82, -0.10]$ & $+0.42 [-1.01, 1.95]$ & $+0.86 [-0.10, 2.04]$ & $-5.88 [-12.77, 0.74]$ \\
48ep $-$ Fast & $-0.12 [-1.27, 1.03]$ & $-0.03 [-0.37, 0.32]$ & $+0.33 [-1.19, 1.82]$ & $-0.13 [-1.02, 0.59]$ & $-5.15 [-11.02, 0.72]$ \\
24ep $-$ \ScopeFact{} & $-0.16 [-1.92, 1.60]$ & $+0.02 [-0.43, 0.49]$ & $+1.83 [0.11, 3.61]$ & $+0.43 [-0.82, 1.71]$ & $+0.74 [-5.59, 7.09]$ \\
48ep $-$ \ScopeFact{} & $+0.37 [-1.28, 2.03]$ & $+0.45 [-0.03, 0.94]$ & $+1.67 [-0.01, 3.42]$ & $-0.56 [-2.02, 0.60]$ & $+1.47 [-4.58, 7.59]$ \\
24ep $-$ \SAMDual{} & $-0.12 [-2.16, 1.90]$ & $-1.13 [-1.86, -0.42]$ & $-1.95 [-4.73, 0.82]$ & $+2.34 [1.18, 3.72]$ & $+12.50 [6.43, 18.75]$ \\
48ep $-$ \SAMDual{} & $+0.41 [-1.52, 2.36]$ & $-0.70 [-1.42, 0.02]$ & $-2.10 [-4.80, 0.54]$ & $+1.34 [0.68, 2.08]$ & $+13.24 [7.03, 19.69]$ \\
\midrule
\multicolumn{6}{@{}l}{\textbf{KINS train split (200 images / 88 occ. / 112 clear)}} \\
NoDistill-24ep & $25.17 [20.60, 29.79]$ & $75.84 [73.82, 77.73]$ & $43.45 [35.25, 51.97]$ & $3.52 [1.89, 5.47]$ & $18.75 [11.76, 26.13]$ \\
NoDistill-48ep & $23.99 [19.58, 28.46]$ & $75.89 [73.89, 77.77]$ & $44.70 [36.73, 53.06]$ & $4.15 [2.22, 6.44]$ & $16.07 [9.52, 23.08]$ \\
\ScopeFactFast{} & $25.76 [21.05, 30.52]$ & $75.92 [73.87, 77.83]$ & $43.94 [35.75, 52.46]$ & $2.91 [1.41, 4.64]$ & $16.07 [9.56, 23.15]$ \\
\ScopeFact{} & $21.69 [17.19, 26.26]$ & $75.47 [73.32, 77.51]$ & $47.55 [39.56, 55.58]$ & $3.60 [2.12, 5.28]$ & $21.43 [13.93, 29.36]$ \\
\SAMDual{} & $21.54 [16.70, 26.69]$ & $70.25 [67.30, 73.03]$ & $53.33 [44.54, 61.93]$ & $3.10 [0.95, 5.84]$ & $8.93 [4.03, 14.53]$ \\
\addlinespace[3pt]
24ep $-$ Fast & $-0.58 [-2.63, 1.50]$ & $-0.08 [-0.44, 0.28]$ & $-1.00 [-4.76, 2.75]$ & $+0.61 [-0.33, 1.66]$ & $+2.68 [-2.50, 8.18]$ \\
48ep $-$ Fast & $-1.76 [-3.96, 0.38]$ & $-0.03 [-0.45, 0.43]$ & $-0.39 [-4.16, 3.24]$ & $+1.24 [-0.16, 2.73]$ & $0.00 [-4.81, 5.04]$ \\
24ep $-$ \ScopeFact{} & $+3.48 [-0.43, 7.42]$ & $+0.37 [-0.22, 0.99]$ & $-2.97 [-8.06, 1.86]$ & $-0.08 [-1.80, 1.67]$ & $-2.68 [-9.82, 4.63]$ \\
48ep $-$ \ScopeFact{} & $+2.30 [-1.57, 6.08]$ & $+0.41 [-0.19, 1.03]$ & $-2.33 [-7.50, 2.75]$ & $+0.55 [-1.56, 2.72]$ & $-5.36 [-13.16, 2.63]$ \\
24ep $-$ \SAMDual{} & $+3.64 [-0.42, 7.62]$ & $+5.59 [4.07, 7.17]$ & $-8.79 [-16.61, -1.33]$ & $+0.42 [-2.51, 2.98]$ & $+9.82 [2.61, 17.27]$ \\
48ep $-$ \SAMDual{} & $+2.46 [-1.27, 6.18]$ & $+5.64 [4.11, 7.28]$ & $-8.09 [-15.36, -1.18]$ & $+1.05 [-1.68, 3.53]$ & $+7.14 [0.00, 14.41]$ \\
\bottomrule
\end{tabular}%
}
\end{table}

\noindent\textbf{Reading Table~\ref{tab:s5_nodistill}.}
The 48-epoch control leads Fast in hidden IoU on the COCOA images used to select thresholds.
On the two remaining cohorts we use full COCOA fits. For both controls the paired hidden IoU intervals against Fast span zero on each cohort.
On \texttt{clean530}, both controls still produce spurious hidden masks on more clear targets than \SAMDual{}.
These comparisons leave the effect of distillation alone unresolved.

\clearpage
\section{Source holdouts and generator transfer}
\label{sec:s6_stage1}

\begin{figure}[!ht]
\begin{minipage}[t]{0.477\linewidth}
\centering
\includegraphics[width=\linewidth]{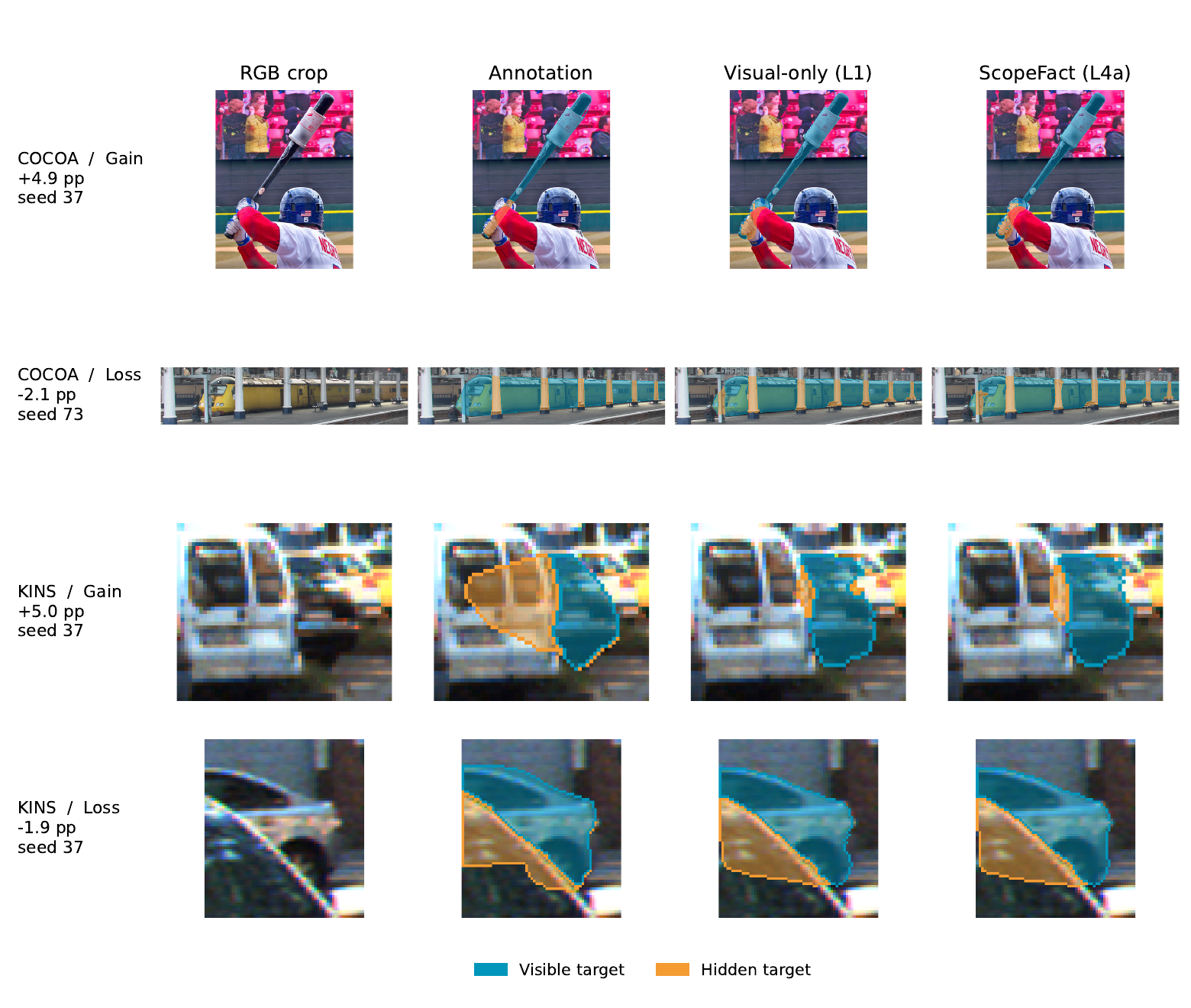}
\caption{\textbf{Development examples.} Changes in hidden IoU for L4a relative to L1 on COCOA (top two) and KINS (bottom two).}
\label{fig:s6_orig}
\end{minipage}\hfill
\begin{minipage}[t]{0.477\linewidth}
\centering
\includegraphics[width=\linewidth]{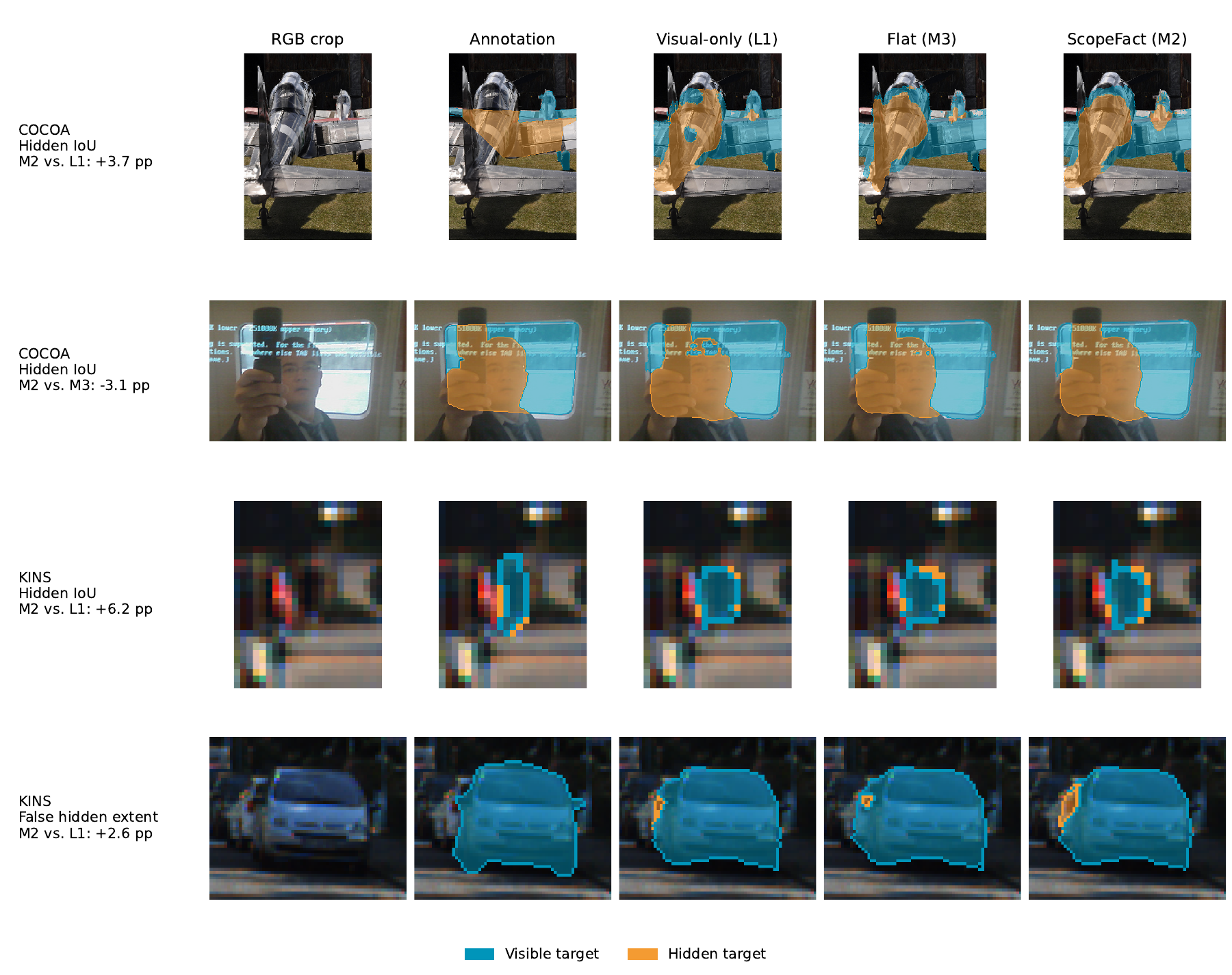}
\caption{\textbf{Source holdouts.} The first three rows show hidden IoU differences. The final row shows false completion on a clear KINS car. Selection was post-hoc.}
\label{fig:s6_holdout}
\end{minipage}
\end{figure}

\begin{minipage}[t]{0.477\linewidth}
\noindent\textbf{Frozen development models.}
Figure~\ref{fig:s6_orig} shows examples from architecture selection. Each single-cue ablation masks that input but retains the original occluder and weak ordering targets and their support. We calibrate thresholds per seed on three-fold out-of-fold COCOA predictions.
In Fig.~\ref{fig:s6_holdout}, M2 is the selected dual-logit model L4a and M3 is the flat three-state model L5.
We froze weights and thresholds from the 512-image experiment and selected one target per image from $200$ further training images per domain.
We excluded images previously used for fitting or selection.
Sampling required available prior features, which limits coverage of KINS.
All three models use the same ground-truth visible boxes and CPU BF16 inference.
We average over common eligible seeds (17, 37, 73) within each image before bootstrapping images.

\medskip
Against the same-capacity visual decoder L1, M2 gains $1.58$~pp $[0.22,2.80]$ in hidden IoU on COCOA ($115$ occluded targets) and $7.66$~pp $[5.71,9.85]$ on KINS ($88$).
Against M3 on COCOA, M2 lowers conditional exposure by $1.55$~pp ($112$ targets, M2 minus M3 interval $[-2.44,-0.81]$) while losing $0.92$~pp of hidden IoU ($[-1.79,-0.11]$).
\end{minipage}\hfill
\begin{minipage}[t]{0.477\linewidth}
\noindent\textbf{How different are the priors?}
Native \SDA{} averages features before the nonlinear mask head.
The teacher and visual control average the resulting per-draw probabilities.
For \pix{}~\cite{ozguroglu2024pix2gestalt} we threshold each synthesized image at grayscale intensity $\leq250$.
The six-draw mean mask requires at least three votes. The OR mask requires one.
Both the first draw and the mean add hidden pixels on $3{,}056/3{,}057$ matched clear COCOA targets and $1{,}877/1{,}877$ on COCOA-cls.
These rates combine generation, interpolation and thresholding.

\medskip
We divide the area added by each prior by the union area of the SAM mask and both additions.
On COCOA, cross-domain KINS and in-domain KINS ($6{,}663$, $6{,}713$ and $4{,}834$ proposals), \pix{} adds $50.16\%$, $56.65\%$ and $61.03\%$, respectively.
\SDA{} adds $11.02\%$, $4.56\%$ and $4.33\%$.
Where either adds pixels ($6{,}661$, $6{,}701$ and $4{,}834$ proposals), the additions overlap by $13.88\%$, $6.58\%$ and $6.45\%$ mean IoU.
The priors propose different regions. Agreement alone cannot establish correctness.
\end{minipage}

\section{Qualitative comparisons}
\label{sec:s7_gallery}

\begin{figure}[!ht]
    \centering
    \includegraphics[width=0.86\textwidth]{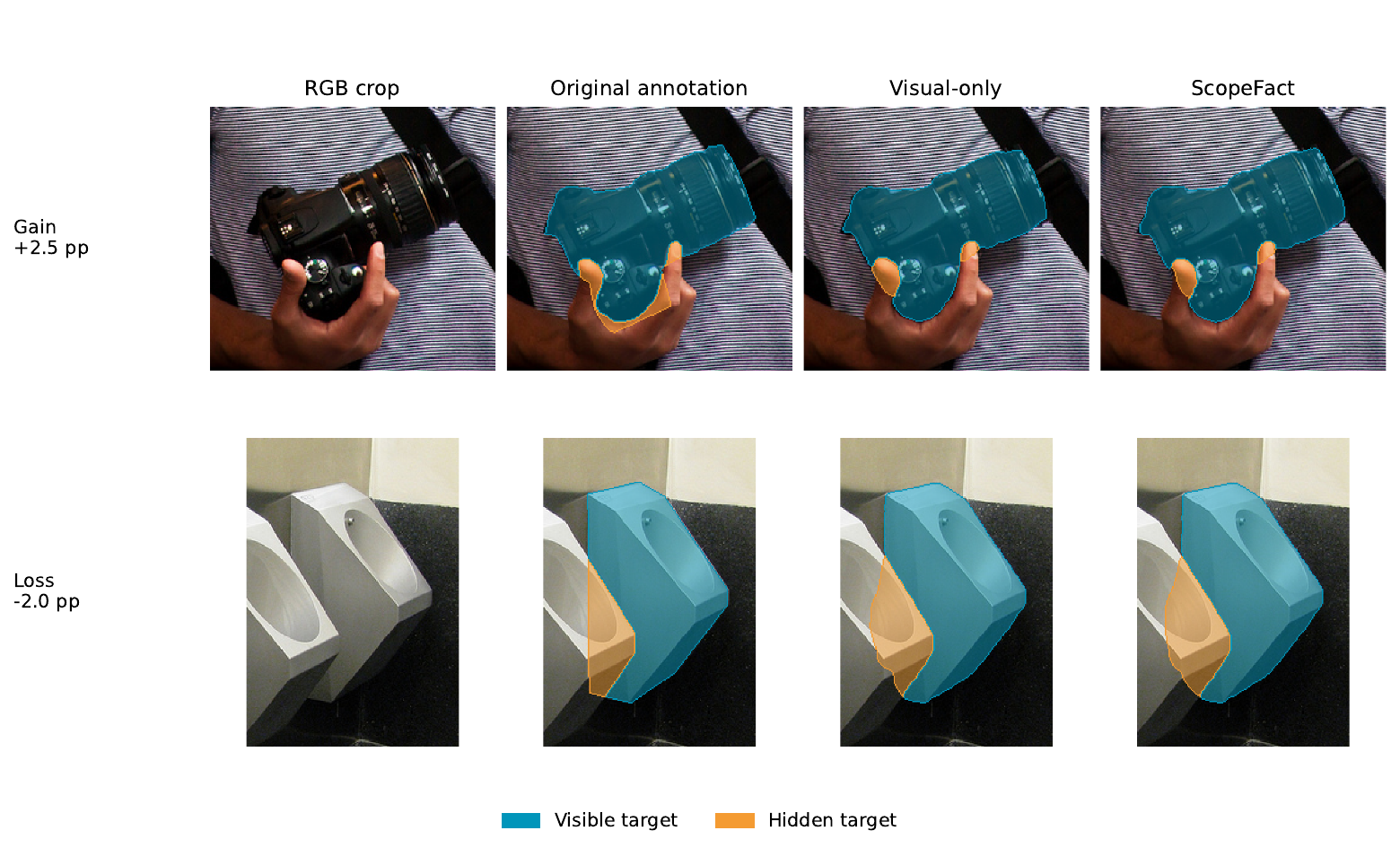}
    \caption{\textbf{COCOA with \VisualOnly{}.} The teacher better traces the camera behind the hand. It extends the rear fixture too far down. Of $3{,}915$ targets, $1{,}949$ improve, $1{,}277$ decline and $689$ tie.}
    \label{fig:gal1}
\end{figure}

\begin{figure}[!ht]
    \centering
    \includegraphics[width=0.86\textwidth]{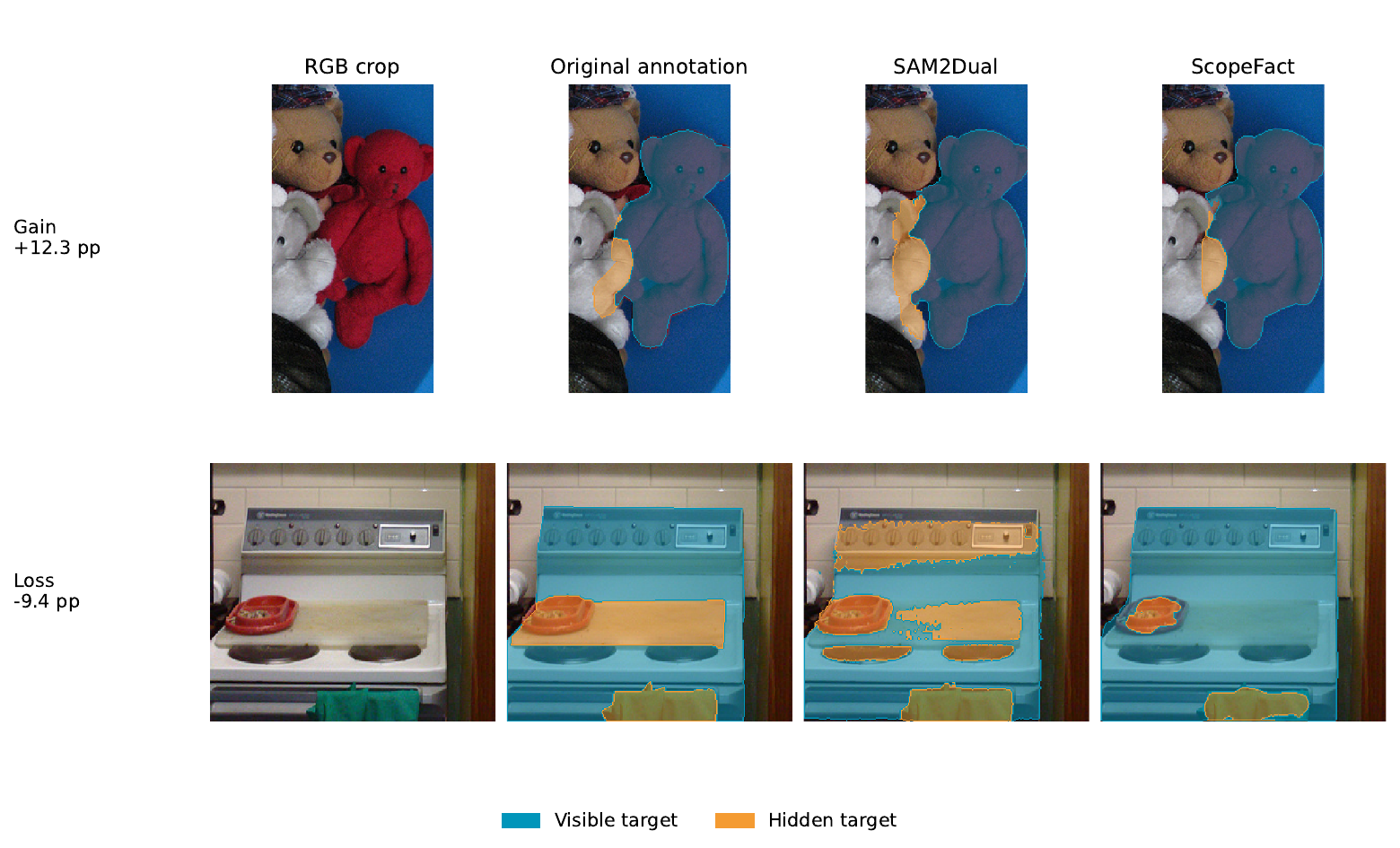}
    \caption{\textbf{COCOA-cls with \SAMDual{}.} \ScopeFact{} trims excess completion on the bear but misses much of the covered stovetop. Of $1{,}816$ targets, $859$ improve, $630$ decline and $327$ tie.}
    \label{fig:gal2}
\end{figure}

\begin{figure}[!ht]
    \centering
    \includegraphics[width=0.86\textwidth]{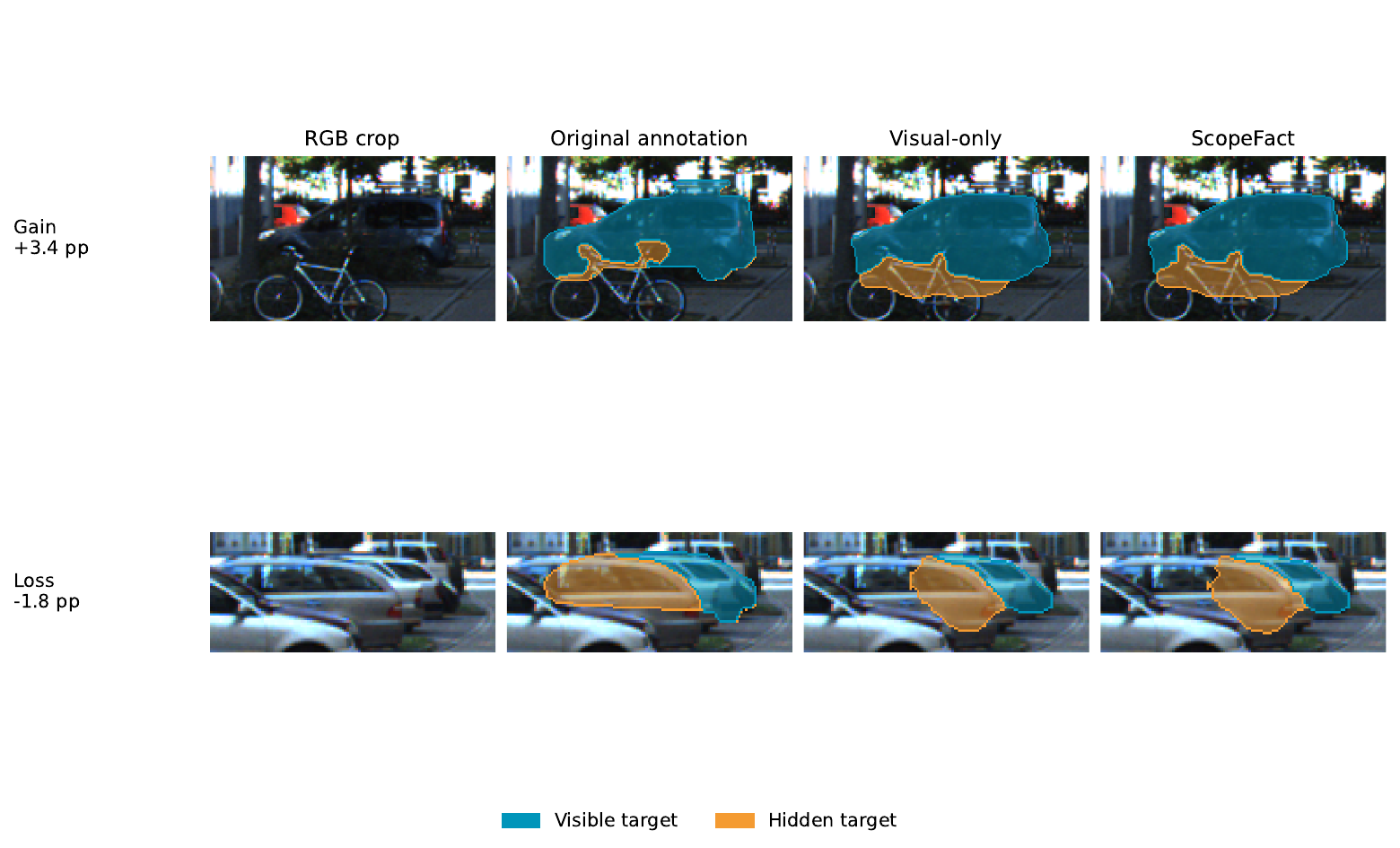}
    \caption{\textbf{COCOA to KINS with \VisualOnly{}.} The teacher recovers more of the car behind the handlebars. Both decoders miss the left extent of the parked car below. Of $36{,}092$ targets, $20{,}894$ improve, $6{,}959$ decline and $8{,}239$ tie.}
    \label{fig:gal3}
\end{figure}

\begin{figure}[!ht]
    \centering
    \includegraphics[width=0.86\textwidth]{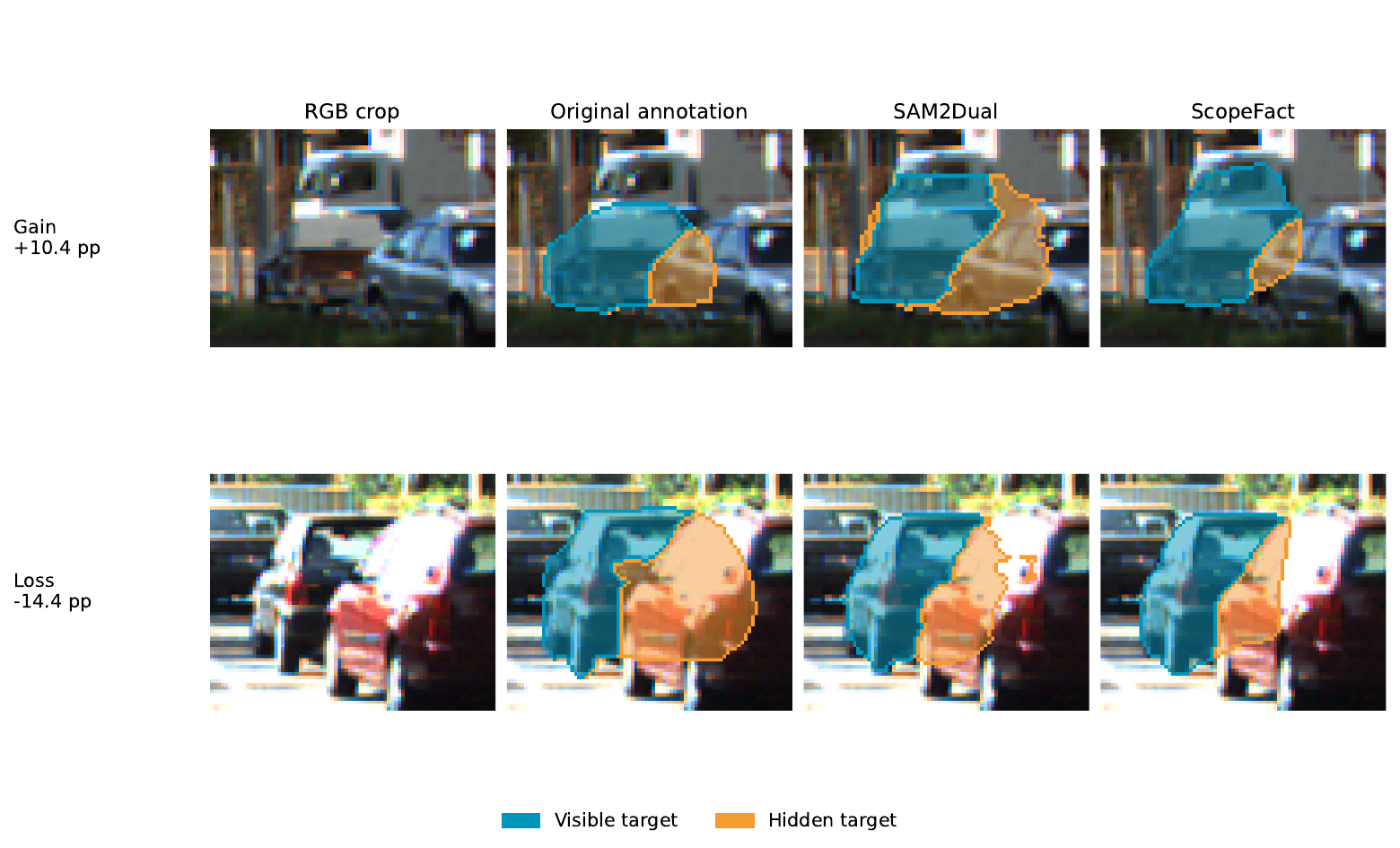}
    \caption{\textbf{COCOA to KINS with \SAMDual{}.} A smaller prediction removes excess area in the first row and omits true hidden area in the second. Of $36{,}092$ targets, $13{,}593$ improve, $16{,}352$ decline and $6{,}147$ tie.}
    \label{fig:gal4}
\end{figure}

\begin{figure}[!ht]
    \centering
    \includegraphics[width=0.86\textwidth]{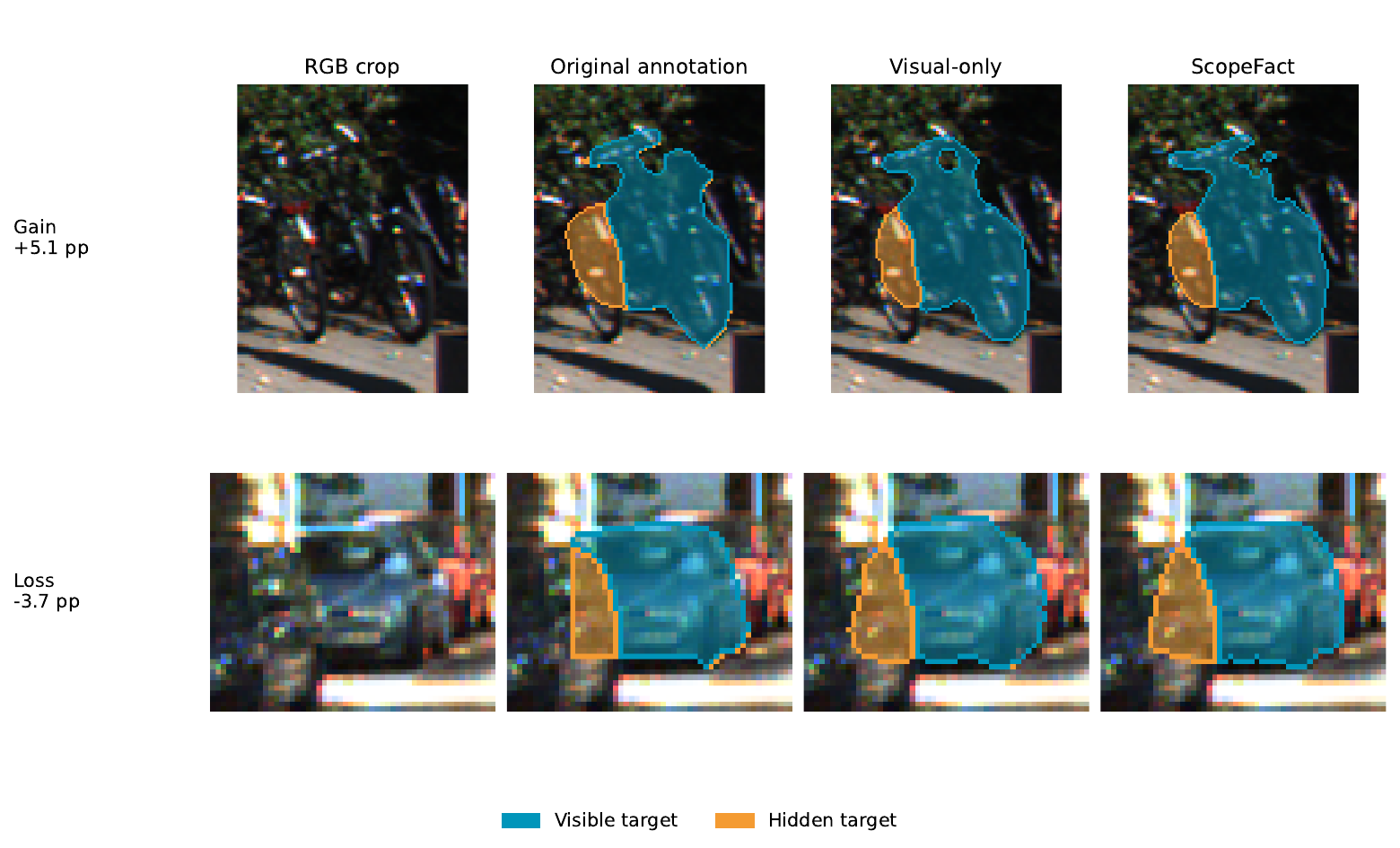}
    \caption{\textbf{KINS to KINS with \VisualOnly{}.} Expanding the hidden region on the left helps in the first row and overshoots the car in the second. Of $39{,}142$ targets, $21{,}792$ improve, $14{,}526$ decline and $2{,}824$ tie.}
    \label{fig:gal5}
\end{figure}

\begin{figure}[!ht]
    \centering
    \includegraphics[width=0.86\textwidth]{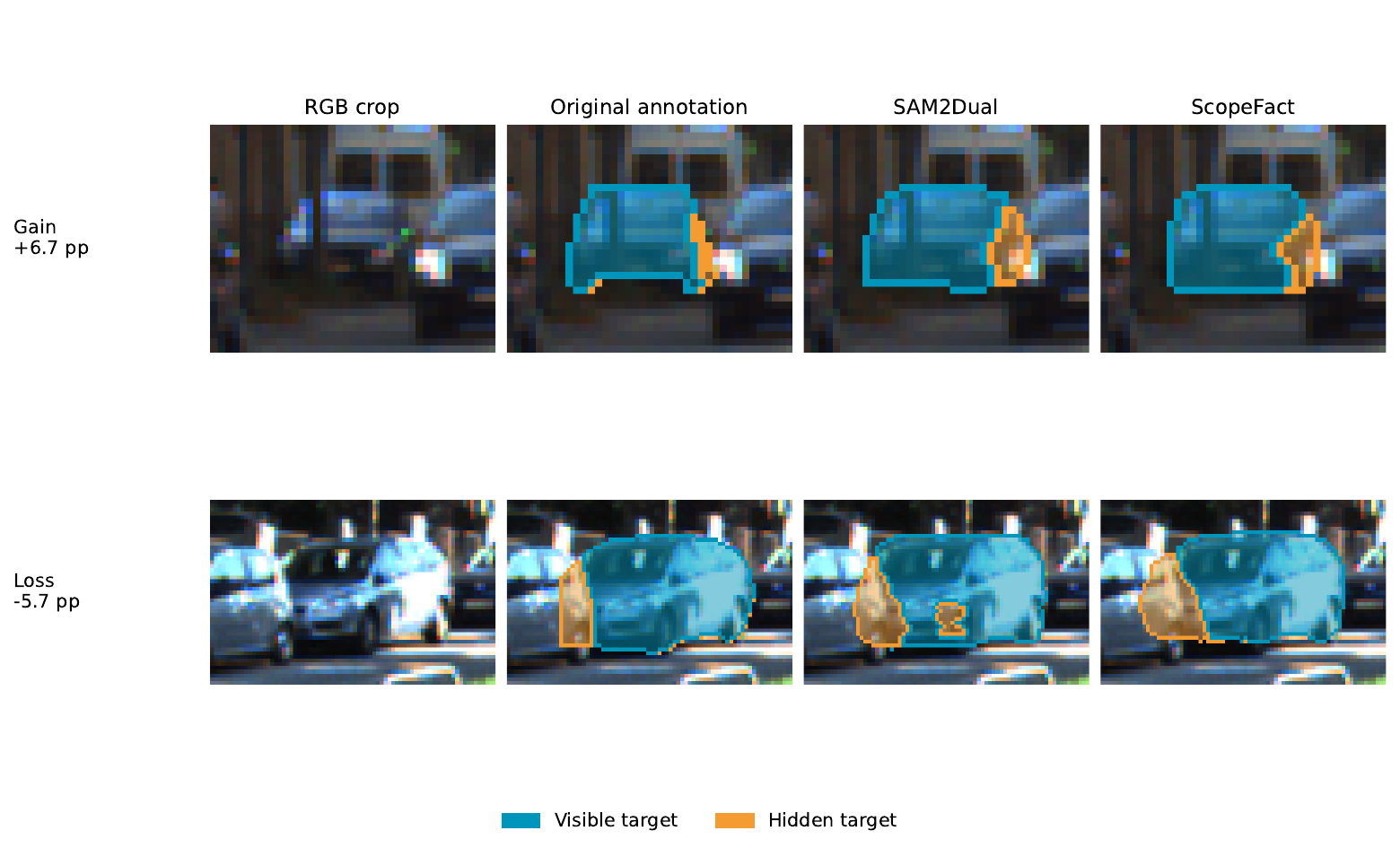}
    \caption{\textbf{KINS to KINS with \SAMDual{}.} Narrow occlusions make the score sensitive to small changes at the right edge (top) and left edge (bottom). Of $39{,}142$ targets, $19{,}659$ improve, $16{,}578$ decline and $2{,}905$ tie.}
    \label{fig:gal6}
\end{figure}

Figures~\ref{fig:gal1}--\ref{fig:gal6} use the shared automatic proposals.
For each comparator we group matched occluded targets by the sign of the hidden IoU difference (\ScopeFact{} minus comparator).
The top row is closest to the median gain and the bottom row to the median loss.
Captions give group sizes including ties. An improvement can still leave substantial error, as in the bicycle scene in Fig.~\ref{fig:gal3}.
Cyan marks visible pixels and orange marks hidden pixels.

\clearpage

\vfill

\clearpage

\vfill

\clearpage

\vfill

\clearpage
\section{Additional results for text, deployment and COCOA-cls}
\label{sec:additional}
\input{tables/s6_external}
\input{tables/s7_lut}
\input{tables/s8_visible}

\clearpage
\input{tables/s9_features}
\clearpage
\input{tables/s10_protocols}
\clearpage
\input{tables/s11_tradeoff}

\paragraph{Figure provenance.}
The left panel of the opening figure is a conceptual illustration. The right panel uses KINS frame \texttt{004022} and recorded predictions. The architecture diagram uses the COCOA development example \texttt{387000\_2} with its ground-truth visible box, archived feature maps and masks from the earlier L4a model (seed 37). The student path illustrates computation only. All quantitative comparisons use the original model outputs.

\twocolumn
{\small
\IfFileExists{ieee_fullname.bst}{\bibliographystyle{ieee_fullname}}{\bibliographystyle{ieeetr}}
\bibliography{references}
}

%% file: authors.tex
\author{%
  \parbox{\dimexpr\textwidth-2\tabcolsep\relax}{\centering
    \normalsize
    Bolin Ren\textsuperscript{1}, Zixuan Chu\textsuperscript{1},
    Dexin Liu\textsuperscript{1}, Junwen Yan\textsuperscript{3},
    Qi Chen\textsuperscript{1}, Mian Zhou\textsuperscript{1},\\
    Xinglin Zhang\textsuperscript{4}, Hongxiu Li\textsuperscript{4},
    Kang Dang\textsuperscript{1}, Sifan Song\textsuperscript{1},
    Jionglong Su\textsuperscript{1,*}, Lei Li\textsuperscript{2,*}\\[5pt]
    \small
    \textsuperscript{1}Academy of Artificial Intelligence and Advanced Technology,\\
    Xi'an Jiaotong-Liverpool University, Suzhou, China\\
    \textsuperscript{2}School of Artificial Intelligence, Beijing Institute of Technology, Beijing, China\\
    \textsuperscript{3}School of Robotics, XJTLU Entrepreneur College (Taicang),\\
    Xi'an Jiaotong-Liverpool University, Taicang, Suzhou, Jiangsu, China\\
    \textsuperscript{4}Shanghai Medical Image Insights\\[3pt]
    \footnotesize
    E-mail\enspace \{Bolin.Ren19, Zixuan.Chu23, Dexin.Liu24, Junwen.Yan25\}@student.xjtlu.edu.cn\\
    \{Qi.Chen02, Mian.Zhou, Jionglong.Su, Sifan.Song, Kang.Dang\}@xjtlu.edu.cn
    \quad \href{mailto:lilei@bit.edu.cn}{lilei@bit.edu.cn}\\
    \href{mailto:xinglin.zhang@imagecore.com.cn}{xinglin.zhang@imagecore.com.cn}
    \quad \href{mailto:leexiux@gmail.com}{leexiux@gmail.com}\\[2pt]
    \textsuperscript{*}Corresponding authors\enspace
    \href{mailto:Jionglong.Su@xjtlu.edu.cn}{Jionglong.Su@xjtlu.edu.cn}
    \quad \href{mailto:lilei@bit.edu.cn}{lilei@bit.edu.cn}
  }%
}
\hypersetup{
  pdfauthor={Bolin Ren, Zixuan Chu, Dexin Liu, Junwen Yan, Qi Chen, Mian Zhou,
    Xinglin Zhang, Hongxiu Li, Kang Dang, Sifan Song, Jionglong Su, Lei Li}
}

%% file: sections/00_abstract.tex
\begin{abstract}
A model can predict an accurate car silhouette despite labeling the handlebar in front of it as visible car bodywork. The challenge is to infer both where the car continues and where it disappears. We introduce ScopeFact-Amodal, a residual decoder that jointly refines a visible mask and a generative shape estimate using depth, appearance and contact with nearby objects.
With identical proposals and shape priors, our teacher improves hidden IoU over a visual decoder by 0.41 to 1.92 percentage points across four full evaluations. After a generator swap without retraining, the gains over the control using the new prior range from $1.09$ to $3.00$ points on fixed subsets. On 150 occluded photos with text requests, the teacher gains $2.46$ points over \SDA{} given the same Qwen3-VL boxes.
Our student, \ScopeFactFast{}, learns from teacher predictions and features on COCOA. On the $7{,}517$-frame KINS benchmark it reaches $18.92\%$ hidden IoU, exceeding its teacher by $2.54$ points (paired 95\% CI $[2.40,2.67]$). For one supplied COCOA box on an RTX~4090, independent runs take $508.93$\,ms for the teacher and $122.00$\,ms for the student (medians). The student provides both masks without diffusion at inference.
\end{abstract}

%% file: sections/01_introduction.tex
\section{Introduction}
\label{sec:intro}

Repainting the car in Fig.~\ref{fig:teaser} requires leaving the post untouched. Moving the same car into another scene requires recovering the bodywork behind the post. Most of the car belongs to both masks. A segmentation system can therefore score well on each request while failing precisely where the answers should differ.

A generative model can trace a plausible outline behind an obstacle~\cite{ozguroglu2024pix2gestalt,zhan2024sdamodal}. Yet even a perfect outline leaves a second decision open. Which pixels inside the outline show the car? A depth discontinuity can locate the post, and patches on either side can indicate that the same surface continues behind it. A cue that locates the post, however, says little about the far edge of the car. Shape and visibility constrain complementary parts of the answer.

This distinction can change which method we prefer. On a fixed KINS subset, refining a \pix{} prior with our COCOA-trained decoder \emph{lowers} amodal IoU by $2.79$ points but \emph{raises} hidden IoU by $1.15$ points relative to the generator's mean mask (Table~\ref{tab:transfer_main}). To understand such changes we evaluate the difference between the complete and visible predictions, including errors on objects that need no completion.

{\clubpenalty=10000
Our method, \textbf{ScopeFact-Amodal}, updates two initial estimates with a single decoder. One estimates visibility and the other estimates object extent. This lets it remove an occluder from the visible mask while retaining the surface behind it. Generating a shape for each box is expensive. We therefore also ask how much a student can recover from the image and visible anchor alone.\par}

\textbf{Joint refinement.} We combine relative depth, appearance continuity and contact with neighboring objects in a residual feature pyramid. The decoder can revise either boundary without forcing the other to move with it.

\textbf{Controlled evaluation.} We hold proposals and shape probabilities fixed across decoders, vary cues and losses in development, and switch generators at test time. Our decoder improves hidden IoU over the visual control with either generator.

\textbf{Diffusion-free inference.} Our student leads the tested models in hidden IoU on KINS under both training protocols. Its transfer gain over the teacher persists when we fix visibility at scoring. We also test how the teacher handles paired text requests for the same object.

%% file: sections/02_related_work.tex
\section{Related Work}
\label{sec:related}

\paragraph{Shape and visibility under occlusion.}
COCOA, COCOA-cls and KINS pair visible and amodal masks~\cite{zhu2017semantic,follmann2019learning,qi2019amodal}. Models complete partial masks~\cite{li2016amodal} by synthesizing appearance~\cite{ehsani2018segan} or learning shape priors~\cite{xiao2021vrsp,sun2022bayesian,gao2023c2fseg}. Objects in front also provide evidence. BCNet models overlapping layers~\cite{ke2021bcnet}, and several methods infer occlusion relations between instances~\cite{zhan2020self,lee2022instaorder,zhang2024hori}. AISFormer predicts visible, amodal and invisible masks jointly~\cite{tran2022aisformer}. We ask what local evidence adds when two decoders start from the same shape and visibility estimates.

\paragraph{Geometry and generative priors.}
Diffusion models~\cite{rombach2022ldm} supply shape and appearance priors for amodal prediction~\cite{zhan2024sdamodal,ozguroglu2024pix2gestalt,tran2024aisdiff}, open-world completion~\cite{ao2025openworld} and video segmentation~\cite{chen2025video}. In concurrent work, GEODE~\cite{chen2026geode} uses a supplied visible mask to predict where the object continues behind an occluder. These boundary predictions guide amodal decoding. In our setting the visible contour itself may be wrong. We revise both masks and compare their difference with the annotated hidden region.

SAMEO adapts a promptable decoder to detector boxes~\cite{tai2025sameo}. SAMBA fuses visible and amodal features~\cite{liu2025samba}, while HIDA uses depth to select a crop around the target~\cite{li2026hida}. These methods differ in the prompts and scores they use (Supplementary Table~S10). We hold the proposals fixed and use output and feature distillation~\cite{hinton2015distilling,romero2015fitnets} to train a student that runs without diffusion.

\paragraph{Which mask does a request refer to?}
LISA and Sa2VA ground language responses in masks~\cite{lai2024lisa,yuan2025sa2va}. AURA reasons about amodal masks from questions~\cite{li2025aura}, and R2SM distinguishes requests for the visible and complete object~\cite{shih2025r2sm}. We pair requests for each object. In preregistered comparisons, decoders share the localization and scope decision for each query.

%% file: sections/03_method.tex
\section{Method}
\label{sec:method}

\begin{figure*}[t]
    \centering
    \input{figures/fig2_architecture_v5}
    \caption{\textbf{Joint refinement of visibility and extent.} The student learns from the teacher, then runs without the generator or contact maps. The TV example shows COCOA development features and masks (L4a, seed 37, ground-truth visible box). Darker shades in $s$ and $g$ indicate higher probabilities.}
    \label{fig:arch}
\end{figure*}

\subsection{Two anchors for one object}
\label{sec:features}

Consider the TV in Fig.~\ref{fig:arch}. A pixel on the cat can lie inside the TV's outline even though all we see there is fur. Given an image $I$ and a box $b$, we predict the visible mask $V$ and the full extent $A$ of the same object. Their difference $H=A\setminus V$ locates the hidden region. An error in either contour can change $H$.

We prompt frozen SAM~2.1 Tiny~\cite{ravi2024sam2} with $b$ and expand the box to include context and the SAM mask. On this $256\times256$ resampled region, let $s$ denote the SAM visibility probability. The teacher, \ScopeFact{}, also takes a shape prior $g$, the mean of eight per-draw \SDA{} mask probabilities~\cite{zhan2024sdamodal}. We initialize extent and visibility with two anchors
\begin{equation}
    a_0=0.05+0.90\max(g,s),\quad
    v_0=a_0(0.03+0.94s).
    \label{eq:anchors}
\end{equation}
The maximum preserves support from either source. Where $g$ is high and $s$ is low, the anchors suggest a hidden surface. The offsets keep both logits finite. To test a different prior we replace $g$ with the six-draw \pix{} mean, keeping the weights and thresholds fixed.

\subsection{Local evidence for occlusion}
\label{sec:evidence}

A depth discontinuity near the SAM boundary can indicate where an occluder begins. We use relative depth from Depth Anything V2~\cite{yang2024depthanythingv2} together with its gradient magnitude and rank. To test whether the surface resembles the visible object, we compare DINOv2~\cite{oquab2024dinov2} patch features with visible prototypes and the nearest visible boundary patch. A Mask R-CNN with a feature pyramid~\cite{he2017maskrcnn,lin2017fpn} supplies contact maps for detections that overlap the target and for other objects near its boundary. We share image encodings across boxes and compute the evidence relative to each target (Supplementary Table~S9).

\subsection{Joint residual refinement}
\label{sec:decoder}

The four anchor channels are $s$, its scaled logit, the signed distance to the SAM boundary and $g$. At each of four stages, a feature pyramid network (FPN) combines the pooled anchors with a learned 16-channel projection of the eleven local evidence channels. The stages have side lengths 32, 64, 128 and 256 and widths 96, 80, 64 and 32, respectively. The first three receive projected SAM features. Each finer stage also receives the upsampled output of its predecessor.

A zero-initialized $1\times1$ convolution predicts three maps $d_0,d_1,d_2$. With sigmoid $\sigma$, we obtain
\begin{equation}
    \begin{aligned}
    p_V &= \sigma\big(\operatorname{logit}(v_0)+d_0-d_2\big),\\
    p_A &= \sigma\big(\operatorname{logit}(a_0)+d_1-d_2\big),\\
    p_H &= p_A(1-p_V).
    \end{aligned}
    \label{eq:logits}
\end{equation}
The shared term $d_2$ shifts both logits. Where the cat covers the TV, $d_0<d_2$ and $d_1=d_2$ would reduce visibility while preserving extent. At inference we resize $p_V,p_A$ to the native region, threshold each independently and compute $H=A\setminus V$. This design (L4a) permits a nonempty $V\setminus A$.

\paragraph{Supervision.}
The mask loss $\mathcal{L}_{\rm mask}$ sums binary cross-entropy and Dice losses for $p_V,p_A,p_H$. During training we also form a distribution over visible, hidden and background states
\begin{equation}
    q=(p_Ap_V,\ p_H,\ 1-p_A).
    \label{eq:joint}
\end{equation}
At a hidden pixel, the likelihood $p_A(1-p_V)$ rewards extending the object while suppressing visibility. We double the weight of the negative log-likelihood $\mathcal{L}_{q}$ on boundary pixels and again on hidden pixels. An auxiliary head predicts foreground occluders on labeled pixels ($\mathcal{L}_{\rm occ}$). On unlabeled pixels with strong depth and contact cues, we supervise weak depth ordering ($\mathcal{L}_{\rm ord}$). The teacher minimizes
\begin{equation}
    \mathcal{L}_{T}=\mathcal{L}_{\rm mask}+0.45\mathcal{L}_q
        +0.15\mathcal{L}_{\rm occ}+0.025\mathcal{L}_{\rm ord}.
    \label{eq:teacher}
\end{equation}

\subsection{A student without diffusion at inference}
\label{sec:fast}

Can the decoder recover hidden surfaces without a proposed completion? \ScopeFactFast{} sets $g$ and the four contact channels to zero during training and inference. The initial extent now depends only on $s$. Depth, appearance and SAM features guide the updates. With a supplied box the student needs no detector. Both decoders have $852{,}596$ trainable parameters.

We copy the teacher weights into the student and keep the teacher fixed. Alongside supervised learning, we minimize $\mathrm{KL}(q_T\Vert q_S)$ with the same pixel weights as the joint loss and match the four FPN outputs~\cite{hinton2015distilling,romero2015fitnets}. We pool these features to $32\times32$, normalize across channels and weight the mean squared feature distance by $0.1$. Zero contact maps disable weak ordering supervision in the student. The ground-truth occluder loss remains active.

% Queue the first two-column table on the page before the experiments.
\input{tables/tab1_cocoa}

For each model and domain, we calibrate $(\tau_V,\tau_A)$ on a $29\times29$ grid with ground-truth visible boxes, maximizing the mean of Dual and hidden IoU. We retain these thresholds after refitting on all training images (Supplementary Table~S0).

For text requests, Qwen3-VL~\cite{bai2025qwen3vl} predicts a box and selects $V$ or $A$. A second variant uses Florence-2~\cite{xiao2024florence2} to localize Qwen's phrase. Both use Qwen's scope and the COCOA-Full teacher.

%% file: figures/fig2_architecture_v5.tex
% Double-column architecture. Distances and crop coordinates are in PDF bp.
% Only the registered image tiles from v4 are reused (COCOA dev 387000_2,
% historical L4a, seed 37, GT visible box). v4's tensor art is not reused.
% The lower path is a schematic and contains no student predictions.
\begingroup%
\definecolor{sfInk}{HTML}{17303F}%
\definecolor{sfDim}{HTML}{40586A}%
\definecolor{sfOchre}{HTML}{A95504}%
\definecolor{sfSand}{HTML}{FFF4E2}%
\definecolor{sfTeal}{HTML}{006D71}%
\definecolor{sfIce}{HTML}{E5F4F2}%
\definecolor{sfBlue}{HTML}{395F97}%
\definecolor{sfRule}{HTML}{BCCCD2}%
\newcommand{\sfTile}[4]{%
  \node[anchor=north west] at (#1,#2)
    {\includegraphics[clip,viewport=#3,width=#4bp]{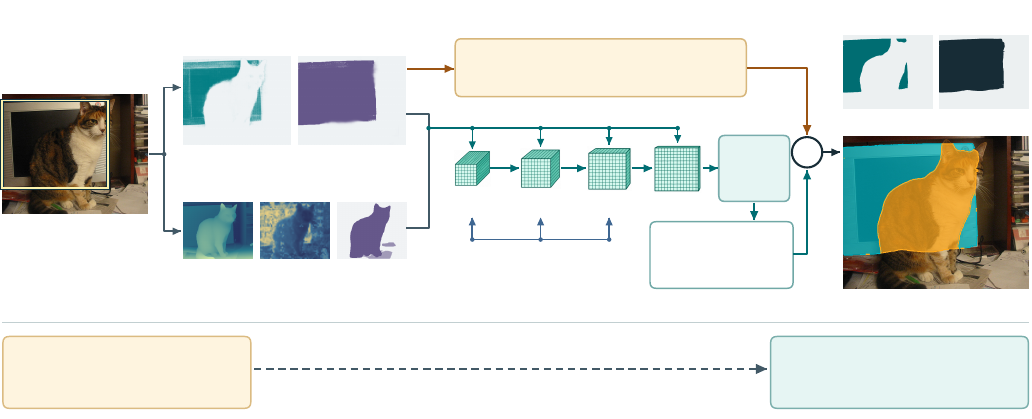}};}%
\begin{tikzpicture}[
   x=1bp,y=-1bp,>=latex,
   every node/.style={font=\sffamily\footnotesize,text=sfInk,inner sep=0pt,outer sep=0pt},
   title/.style={font=\sffamily\fontsize{9}{10}\selectfont\bfseries},
   bold/.style={font=\sffamily\footnotesize\bfseries},
   flow/.style={draw=sfDim,line width=.8bp,->},
   cue/.style={flow,draw=sfTeal},
   prior/.style={flow,draw=sfOchre},
   sam/.style={flow,draw=sfBlue},
   train/.style={flow,dash pattern=on 2.6bp off 1.8bp},
   module/.style={rounded corners=2.5bp,line width=.55bp},
]
\path[use as bounding box] (0,0) rectangle (495,193);
% ROI and feature channels
\node[title] at (31,6) {Input region};
\node[bold] at (31,28) {TV behind a cat};
\sfTile{0}{36}{1 98.29 71 155.71}{62}
\node at (31,94) {RGB + box};
\node at (31,105) {$256\times256$ ROI};
\draw[flow] (62,61.5) -- (68,61.5) |- (74,35);
\draw[flow] (68,61.5) |- (71,103);
\fill[sfDim] (68,61.5) circle (1.1bp);
\node[title,text=sfOchre] at (127,6) {Anchor maps (4 ch)};
\sfTile{75}{15}{88 131.70 139.2 173.70}{50}
\sfTile{129}{15}{143.2 131.70 194.4 173.70}{50}
\node at (100,63) {SAM 2.1 $s$};
\node at (154,63) {SDAmodal $g$};
\node[title,text=sfTeal] at (127,78) {Local cues (11 ch)};
\sfTile{71}{86}{88 76.97 121 104.03}{32}
\sfTile{110}{86}{125 76.97 158 104.03}{32}
\sfTile{150}{86}{162 77.23 194.35 103.77}{32}
\node at (84,120) {Depth\,\textcolor{sfTeal}{(3)}};
\node at (124.8,120) {DINOv2\,\textcolor{sfTeal}{(4)}};
\node at (168,120) {Contact\,\textcolor{sfTeal}{(4)}};
% The anchor probabilities bypass the residual network.
\node[title] at (244,6) {Residual FPN};
\draw[module,draw=sfOchre!60,fill=sfSand] (193,14) rectangle (295,42);
\node[text=sfOchre] at (244,22) {$a_0 = 0.05 + 0.90\max(s,g)$};
\node[text=sfOchre] at (244,34) {$v_0 = a_0(0.03+0.94s)$};
\draw[prior] (179,30) -- (193,30);
\draw[prior] (295,30) -- (309,30);
\draw[prior] (302,30) |- (309,106);
\fill[sfOchre] (302,30) circle (1.2bp);
% Pooled anchors and projected local evidence reach every stage.
\draw[prior] (186,30) -- (186,48);
\fill[sfOchre] (186,30) circle (1.2bp);
\draw[cue] (182,103) -| (186,54);
\draw[sfTeal,line width=.8bp] (186,51) -- (283,51);
\draw[draw=sfTeal,fill=white,line width=.65bp] (186,51) circle (2.8bp);
\draw[sfOchre,line width=.9bp] (184.95,49.6) -- (184.95,52.4);
\draw[sfTeal,line width=.9bp] (187.05,49.6) -- (187.05,52.4);
\draw[sfBlue,line width=.8bp] (31,112) |- (256,136);
\node[text=sfBlue,fill=white,inner sep=2bp] at (111,136) {Projected SAM features (16 per scale)};
% Four learned stages with increasing spatial resolution.
\foreach \cx/\side/\width/\hh in {202/32/96/9,229/64/80/10,256/128/64/11,283/256/32/12}{
  \draw[cue] (\cx,51) -- (\cx,{69-\hh});
  \fill[sfTeal] (\cx,51) circle (1.0bp);
  \ifnum\side<256
    \draw[sam] (\cx,136) -- (\cx,{73+\hh});
    \fill[sfBlue] (\cx,136) circle (1.0bp);
    \draw[cue] ({\cx+11},72) -- ({\cx+16},72);
  \fi
  \begin{scope}[shift={(\cx,73)}]
    \filldraw[draw=sfTeal,fill=sfTeal!25,line width=.5bp]
        (-11,-\hh) -- (-8,{-\hh-3}) -- (11,{-\hh-3}) -- (8,-\hh) -- cycle;
    \filldraw[draw=sfTeal,fill=sfTeal!42,line width=.5bp]
        (8,-\hh) -- (11,{-\hh-3}) -- (11,{\hh-3}) -- (8,\hh) -- cycle;
    \filldraw[draw=sfTeal,fill=sfIce,line width=.5bp] (-11,-\hh) rectangle (8,\hh);
    \node at (-1.5,0) {$\side^2$};
    \node[fill=white,inner sep=.7bp] at (0,21) {\width\,ch};
  \end{scope}
}
% Two learned corrections plus independent sigmoid thresholds.
\node[title] at (347,6) {Joint refinement};
\draw[module,draw=sfTeal!70,fill=sfIce] (309,14) rectangle (385,46);
\draw[module,draw=sfInk!50,fill=sfInk!5] (309,90) rectangle (385,122);
\node at (347,23) {$\operatorname{logit}(v_0)+d_0-d_2$};
\node at (347,37) {Sigmoid, $\tau_V$};
\node at (347,99) {$\operatorname{logit}(a_0)+d_1-d_2$};
\node at (347,113) {Sigmoid, $\tau_A$};
\draw[cue,preaction={draw=white,line width=3bp,-}] (294,72) -- (318,72);
\draw[module,draw=sfTeal,fill=white] (318,57) rectangle (376,80);
\node[bold,text=sfTeal] at (347,63) {$1\times1$ conv};
\node at (347,74) {$d_0,\ d_1,\ d_2$};
\draw[cue] (347,57) -- (347,46);
\draw[cue] (347,80) -- (347,90);
% Archived output crops for the same example only.
\node[title] at (445,6) {Mask predictions};
\draw[flow] (385,30) -- (394,30);
\draw[flow] (385,106) -- (394,106);
\sfTile{394.5}{14}{404.7 148.80 447.5 183.90}{39}
\sfTile{394.5}{90}{451.1 148.80 493.9 183.90}{39}
\node[bold,text=sfTeal] at (414,53) {Visible $V$};
\node[bold] at (414,129) {Amodal $A$};
\draw[flow] (433.5,30) -- (439,30) |- (444,68);
\draw[sfDim,line width=.8bp] (433.5,106) -- (439,106) -- (439,68);
\sfTile{445}{47.5}{404.7 62.42 493.9 135.59}{50}
\node[bold,text=sfOchre] at (470,40) {Hidden TV};
\node at (470,96) {$H=A\setminus V$};
% Training and the separate, diffusion-free inference path.
\draw[sfRule,line width=.6bp] (0,144) -- (495,144);
\fill[sfIce] (0,168) rectangle (495,193);
\node[bold,anchor=west] at (3,156) {Training only};
\node[anchor=west] at (72,156) {ScopeFact-8 teacher};
\draw[train] (153,156) -- (367,156) -- (367,169);
\node[fill=white,inner sep=2bp] at (261,156) {Weight initialization, joint KL, feature matching};
\node[bold,anchor=west,text=sfTeal] at (3,176) {Fast inference};
\node[anchor=west,text=sfTeal] at (3,186) {No diffusion};
\node at (115,180.5) {SAM + depth + DINOv2};
\draw[sfTeal!40,line width=.6bp] (172,174) -- (172,187);
\node at (221,180.5) {$g=0$, contact $=0$};
\draw[cue] (264,180.5) -- (302,180.5);
\draw[module,draw=sfTeal,fill=white] (302,169) rectangle (432,192);
\node[bold,text=sfTeal] at (367,175) {ScopeFact-Fast};
\node at (367,186) {Residual FPN + joint updates};
\draw[cue] (432,180.5) -- (453,180.5);
\node at (475,180.5) {$V,\ A,\ H$};
\end{tikzpicture}%
\endgroup%

%% file: tables/tab1_cocoa.tex
\begin{table*}[!t]
\centering
\caption{\textbf{Visible and amodal segmentation with shared proposals.} COCOA has 1,323 photos, 12,753 targets (7,803 occluded) and 258 strict pairs. COCOA-cls has 1,223 photos, 3,799 targets (1,884 occluded) and 134 strict pairs. For 80-class COCOeval, $\Delta$AP is method minus \ScopeFact{} (pp, paired 95\% CI). Bold marks the best point estimates (\%).}
\label{tab:cocoa_main}
\footnotesize
\setlength{\tabcolsep}{1.9pt}
\resizebox{\ifdim\width>\linewidth\linewidth\else\width\fi}{!}{%
\begin{tabular}{@{}lrrrrrrrrrrrr@{}}
\toprule
& \multicolumn{6}{c}{COCOA (42,124 proposals)} & \multicolumn{6}{c}{COCOA-cls (39,698 proposals)} \\
\cmidrule(lr){2-7}\cmidrule(l){8-13}
Method & Vis. & Amod. & Hid. & Dual & Cond.$\downarrow$ & Strict & Hid. & Dual & Cond.$\downarrow$ & Strict & AP$_A$ & $\Delta$AP$_A$ [95\% CI] \\
\midrule
InstaOrderNet-o+hull & $42.60$ & $40.47$ & $7.05$ & $41.54$ & $55.86$ & $0.00^\dagger$ & $12.15$ & $81.41$ & $55.60$ & $0.00^\dagger$ & $43.63$ & $-5.41\,[-6.39,-4.54]$ \\
PCNet-M (native order) & $42.60$ & $33.57$ & $2.57$ & $38.08$ & $61.85$ & $0.00^\dagger$ & $4.61$ & $76.25$ & $62.40$ & $0.00^\dagger$ & $31.81$ & $-17.24\,[-18.94,-15.69]$ \\
PCNet-M & $42.60$ & $39.32$ & $2.13$ & $40.96$ & $67.92$ & $0.00^\dagger$ & $4.39$ & $80.94$ & $65.19$ & $0.00^\dagger$ & $42.60$ & $-6.44\,[-7.48,-5.58]$ \\
SAM2 + PCNet-M (native order) & $42.60$ & $39.23$ & $2.57$ & $40.91$ & $69.78$ & $0.00^\dagger$ & $4.61$ & $80.81$ & $70.03$ & $0.00^\dagger$ & $42.16$ & $-6.88\,[-7.93,-5.91]$ \\
\pix{} (first draw) & $42.60$ & $35.76$ & $9.86$ & $39.18$ & $24.35$ & $0.00^\dagger$ & $17.87$ & $76.79$ & $21.35$ & $0.00^\dagger$ & $31.23$ & $-17.81\,[-19.43,-16.68]$ \\
\pix{}-6-mean & $42.60$ & $36.91$ & $10.98$ & $39.76$ & $\mathbf{23.55}$ & $0.00^\dagger$ & $20.30$ & $77.72$ & $\mathbf{20.50}$ & $0.00^\dagger$ & $33.18$ & $-15.86\,[-17.40,-14.76]$ \\
SAM2-SDAmodal-1 & $42.60$ & $42.56$ & $13.74$ & $42.58$ & $31.12$ & $0.00^\dagger$ & $25.41$ & $82.73$ & $29.40$ & $0.00^\dagger$ & $47.48$ & $-1.56\,[-2.01,-1.24]$ \\
SAM2-SDAmodal-2 & $42.60$ & $42.62$ & $13.99$ & $42.61$ & $30.80$ & $0.00^\dagger$ & $25.88$ & $82.77$ & $29.14$ & $0.00^\dagger$ & $47.55$ & $-1.49\,[-1.94,-1.17]$ \\
SAM2-SDAmodal-8 & $42.60$ & $42.66$ & $14.12$ & $42.63$ & $30.55$ & $0.00^\dagger$ & $26.21$ & $82.80$ & $28.81$ & $0.00^\dagger$ & $47.55$ & $-1.49\,[-1.94,-1.17]$ \\
\midrule
\SAMDual{} & $42.37$ & $42.83$ & $15.12$ & $42.60$ & $33.20$ & $80.23$ & $27.32$ & $82.55$ & $34.24$ & $82.09$ & $47.34$ & $-1.70\,[-2.29,-1.13]$ \\
\VisualOnly{} & $\mathbf{42.97}$ & $43.04$ & $16.36$ & $43.00$ & $28.59$ & $89.53$ & $30.46$ & $83.14$ & $27.81$ & $91.04$ & $47.82$ & $-1.22\,[-1.54,-0.99]$ \\
\ScopeFactFast{} & $42.80$ & $43.28$ & $16.65$ & $43.04$ & $26.40$ & $94.19$ & $30.88$ & $83.16$ & $26.53$ & $95.52$ & $48.14$ & $-0.90\,[-1.46,-0.28]$ \\
\ScopeFact{} & $42.89$ & $\mathbf{43.41}$ & $\mathbf{16.77}$ & $\mathbf{43.15}$ & $27.92$ & $\mathbf{95.74}$ & $\mathbf{31.05}$ & $\mathbf{83.40}$ & $28.30$ & $\mathbf{97.76}$ & $\mathbf{49.04}$ & --- \\
\bottomrule
\end{tabular}%
}
\par\smallskip\begin{minipage}{\textwidth}\footnotesize
$^\dagger$Copying the SAM visible mask forces a tie. Strict counts ties as failures. See Supplementary Tables~S1 and S8 for sensitivity and visible AP.
\end{minipage}
\end{table*}

%% file: sections/04_experiments.tex
\section{Experiments}
\label{sec:experiments}

\subsection{Shared proposals and metrics}
\label{sec:setup}

We evaluate COCOA, COCOA-cls~\cite{zhu2017semantic,follmann2019learning,lin2014coco} and KINS~\cite{qi2019amodal,geiger2012kitti}. All methods in each protocol receive the same proposals. We greedily match them in descending confidence order to the remaining ground-truth visible box of highest IoU, requiring $\mathrm{IoU}\ge0.50$ regardless of class. COCOeval matches masks separately for AP.

\paragraph{Controls.}
\VisualOnly{} uses the same decoder capacity, SAM features and eight-draw shape probabilities as \ScopeFact{}. It drops depth, appearance, contact and the auxiliary and joint losses. We measure their combined effect here and vary them separately in development. \SAMDual{} tunes the native SAM decoder to predict both masks. Its capacity, learning rate and resolution differ from ours (Supplementary Sec.~S1).

\paragraph{Metrics.}
We average visible and amodal IoU over all targets and call their mean Dual. Hidden IoU compares $P_H=P_A\setminus P_V$ with $G_H=G_A\setminus G_V$ on occluded objects, where $P$ and $G$ denote predictions and annotations. Misses score zero on every applicable IoU.

For $C=|P_A\cap G_H|>0$, \emph{Conditional Exposure} (Cond.) measures the fraction of covered hidden pixels labeled visible, $(C-|P_H\cap G_H|)/C$. We pair methods on common eligible targets. On matched clear objects, \emph{Clear False Extent} measures spurious completion as $|P_H|/|G_A\cup P_H|$.

\emph{Strict Reversal} tests whether the two predictions prefer opposite masks. We perturb the same SAM mask toward or away from a predicted occluder, matching area and boundary-distance histograms. We retain pairs for which the two annotations favor opposite candidates by at least $0.02$ IoU each. Both predictions must reproduce these preferences. A copied SAM mask ties by construction, so we compare Strict only among decoders that revise visibility.

We bootstrap photos with all their targets, sharing draws across methods ($10{,}000$ for masks, $1{,}000$ for AP). Scores are percentages and paired differences are in percentage points (pp) with pointwise 95\% intervals.

\input{tables/tab2_kins}

\subsection{Refining the same prior on COCOA}
\label{sec:cocoa}

On COCOA, \ScopeFact{} reaches $16.77\%$ hidden IoU and $95.74\%$ Strict Reversal (Table~\ref{tab:cocoa_main}). It gains $+2.65$ pp $[2.41,2.89]$ hidden IoU over SAM2--\SDA{} with eight draws. Against \VisualOnly{}, which already learns to refine the same prior, the gain is $+0.41$ pp $[0.27,0.56]$. On $3{,}057$ matched clear objects the fraction with any predicted hidden area falls from $36.83\%$ to $22.44\%$ ($-14.39$ pp $[-15.93,-12.92]$). Thus the decoder also learns to withhold a completion.

\begin{figure}[t]
    \centering
    \includegraphics[width=\columnwidth]{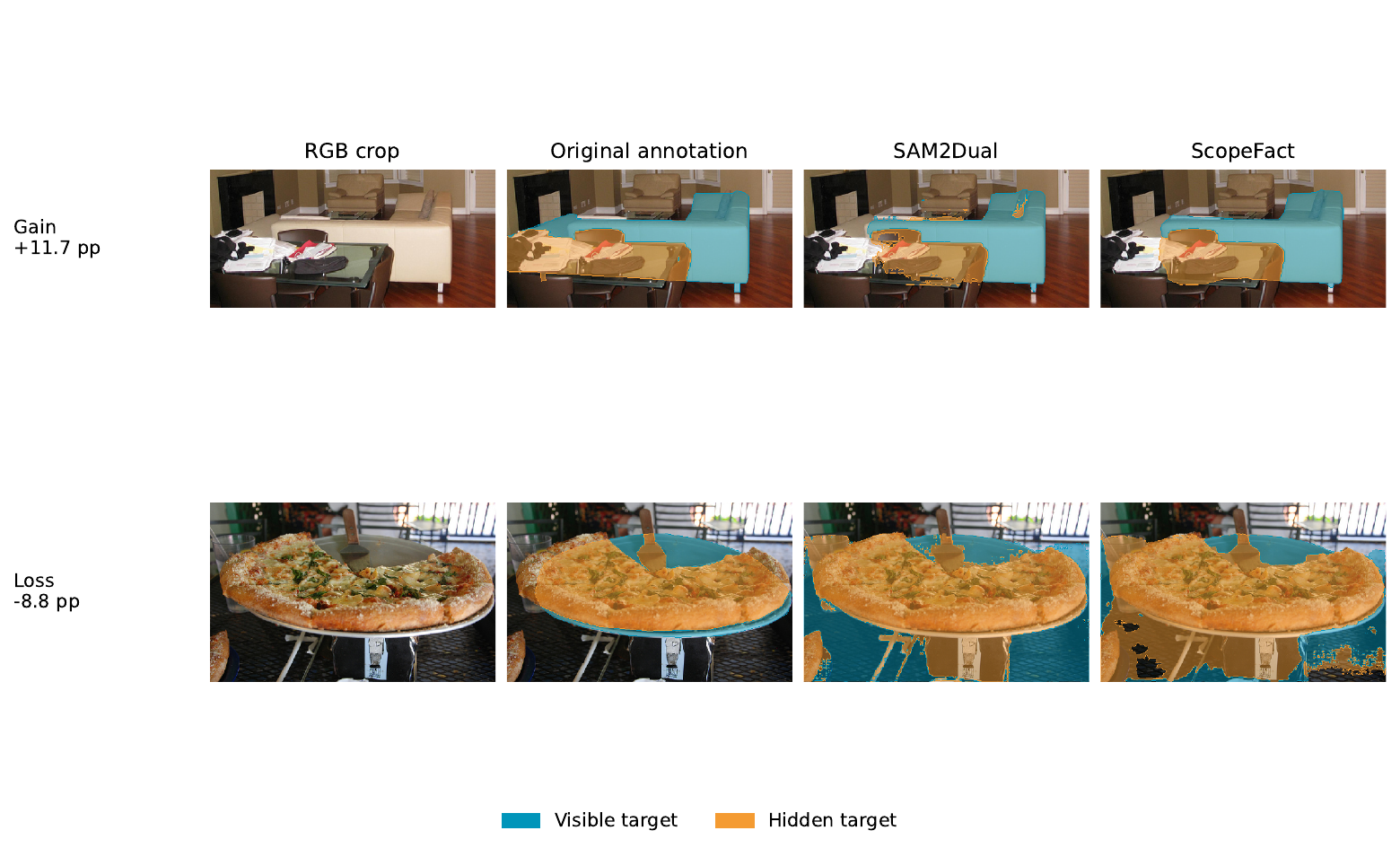}
    \caption{\textbf{Recovering a sofa and overextending a stand.} Relative to \SAMDual{}, \ScopeFact{} recovers the sofa behind the table ($+11.7$ pp hidden IoU) but extends the pizza stand into the background ($-8.8$ pp). Each COCOA example is nearest the median change within its gain or loss group.}
    \label{fig:qual_main}
\end{figure}

The COCOA difference between teacher and student is small ($+0.12$ pp $[-0.15,0.38]$, teacher minus student). On COCOA-cls the teacher reaches $49.04\%$ amodal AP and gains $+0.60$ pp $[0.20,0.97]$ hidden IoU over \VisualOnly{}. Figure~\ref{fig:qual_main} illustrates both recovery and overextension.

\paragraph{Detector pretraining.}
COCO \texttt{train2017} includes $1{,}175/1{,}323$ COCOA and $1{,}090/1{,}223$ COCOA-cls photos. On the $133$ disjoint COCOA-cls photos, the teacher's gain over \VisualOnly{} reverses to $-0.16$~pp~$[-1.25,0.79]$.

{\interlinepenalty=10000
For $84$ unseen in prior work it is $-0.23$~pp~$[-2.10,1.44]$. Both intervals span zero (Supplementary Table~S1).\par}

\subsection{What transfers to KINS?}
\label{sec:kins}

All $7{,}517$ scored KINS frames are disjoint from COCO \texttt{train2017}. With COCOA training and a frozen COCO detector, the teacher gains $+1.70$ pp $[1.65,1.75]$ hidden IoU over \VisualOnly{} (Table~\ref{tab:kins_main}). \SAMDual{} scores $18.51\%$, ahead of the teacher at $16.39\%$. Fast reaches $18.92\%$, exceeding its teacher by $2.54$ pp $[2.40,2.67]$.

\paragraph{Does Fast simply shrink the visible mask?}
Its visible IoU changes by $-0.10$ pp $[-0.12,-0.08]$ relative to the teacher. We replace predicted visibility with the annotation only at scoring and measure $\mathrm{IoU}(P_A\setminus G_V,G_H)$ on the same $50{,}894$ occluded objects. Fast still gains $2.00$ pp $[1.88,2.11]$. The predicted extents alone thus differ in quality. On $35{,}401$ objects where both cover true hidden pixels, Conditional Exposure also falls ($-4.82$ pp $[-5.12,-4.53]$). A source-domain prior might hinder transfer, but prior access, contact and training change together.

\paragraph{Two diffusion-free options.}
Against \SAMDual{}, Fast gains only $0.41$ pp hidden IoU, yet gains $2.56$ pp visible IoU and $20.17$ pp Strict Reversal. Both revise visibility on the same candidate pairs. Fast also has higher Dual and amodal AP and lower mean Conditional Exposure on each model's eligible set. \SAMDual{} has higher hidden recall, slightly higher hidden IoU with fixed $G_V$, and fewer false completions on clear objects. These are descriptive comparisons without direct paired intervals (Supplementary Table~S11).

With KINS training, Fast reaches $36.79\%$ hidden IoU, $0.20$ pp $[0.14,0.26]$ above the teacher. The teacher leads on Strict ($96.14\%$ versus $95.09\%$). KINS \pix{} results cover only the fixed \texttt{priority-200} subset. Two scoring retries resolved a geometry mismatch and a request for unavailable full-set masks. Predictions and annotations remained unchanged (Supplementary Table~S2).

\input{tables/tab3_ablations}
\input{tables/tab4_transfer}

\subsection{Which cues change the prediction?}
\label{sec:ablations}

To separate inputs from supervision, we trained on 512 COCOA images across three seeds and calibrated each variant separately on out-of-fold predictions (Table~\ref{tab:ablations_main}). Adding depth, appearance and contact with the loss fixed (L2 minus L1) gains $+3.71$ pp $[2.91,4.57]$ hidden IoU on KINS development images.

On COCOA the gain is smaller and the interval includes zero ($+0.86$ pp $[-0.29,2.03]$). Removing DINOv2 from L4a gives the largest individual drop on KINS ($-2.95$ pp).

Enforcing nesting (L4b) costs $0.70$ pp hidden IoU and raises Conditional Exposure by $2.14$ pp on KINS. KINS development images thus influenced the choice of L4a. The transfer experiment tests new frames in a domain seen during model selection. The full evaluations use one seed (37). Supplementary Sec.~S6 reports a second check on held-out training images, with ground-truth boxes and frozen development weights.

\subsection{Changing the generator}
\label{sec:transfer}

Replacing \SDA{} with \pix{} without refitting lowers the teacher's hidden IoU by $0.93$ to $6.39$ pp on the same images (Table~\ref{tab:transfer_main}). Against the visual decoder using that replacement prior, however, the teacher gains $1.09$ to $3.00$ pp and reduces Clear False Extent in all four settings. These settings share 400 distinct images (two groups of 200).

On COCOA-to-KINS transfer the teacher gains $1.15$ pp hidden IoU over the native six-draw mean while losing $2.79$ pp amodal IoU. The gain over the visual decoder shrinks on this transfer split and grows in the other three settings (Supplementary Sec.~S11). The two generators can therefore differ in absolute quality and in how much the same decoder can improve their proposals.

\input{tables/tab5_efficiency}

\subsection{What does the student save?}
\label{sec:efficiency}

\begin{figure}[t]
    \centering
    \includegraphics[width=\columnwidth]{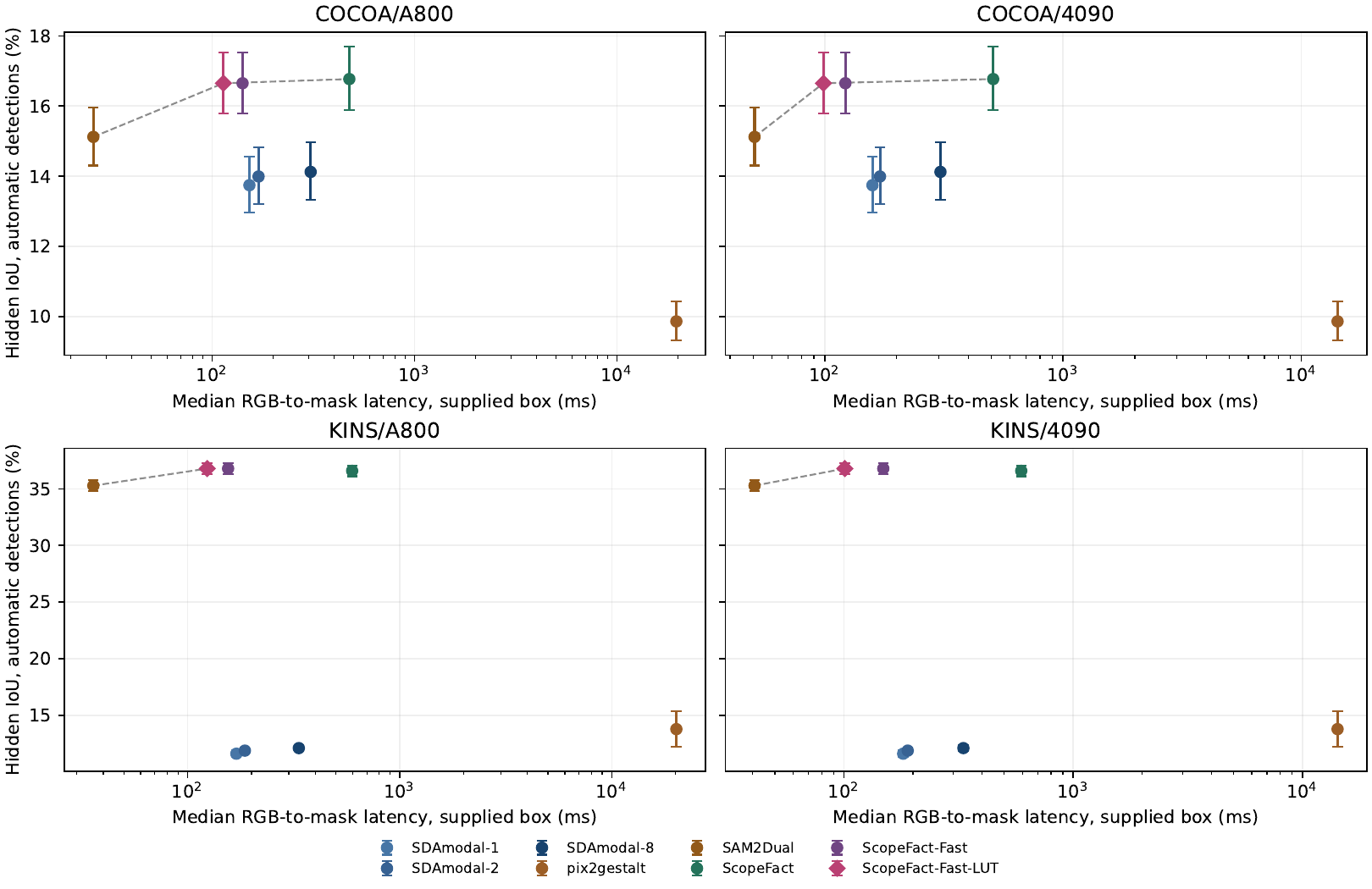}
    \caption{\textbf{Hidden IoU and latency.} Accuracy uses automatic proposals. Latency uses one supplied box on 30 training photos per domain. Rows show COCOA and in-domain KINS, columns the A800 and RTX~4090. Supplementary Fig.~S1 includes detection.}
    \label{fig:pareto}
\end{figure}

For one COCOA box on an RTX~4090, independent runs take $508.93$\,ms for the teacher and $122.00$\,ms for Fast (medians, Table~\ref{tab:efficiency_main}). Including detection, \SAMDual{} takes $146.53$\,ms per image and Fast takes $1{,}068.93$\,ms in these independent runs. Fast still runs the depth and appearance encoders (Fig.~\ref{fig:pareto}).

\paragraph{Paired optimization runs.}
A lookup table (LUT) maps 8-bit RGB to BF16 encoder inputs. We also reuse projected SAM features across boxes. On 30 photos per setting, \texttt{lookup\_v2} lowers the RTX~4090 single-box median from $120.55$ to $98.66$\,ms on COCOA ($1.22\times$, P95 $143.96$\,ms) and from $125.91$ to $100.80$\,ms on KINS ($1.25\times$). Only the COCOA single-box median falls below 100\,ms.

{\interlinepenalty=10000
With detection, the paired COCOA median falls from $1{,}391.72$ to $1{,}134.66$\,ms. Cross-domain timing reuses COCOA training RGB.\par}

{\interlinepenalty=10000
Original and LUT masks agree on all $483{,}921$ proposals (A800$\to$A800). RTX~4090 checks cover source calibration BF16 features and outputs on 30 timing photos per setting.\par}

\paragraph{Is distillation necessary?}
Both post-hoc NoDistill controls remove teacher initialization and distillation losses. The 48-epoch run also doubles the steps and extends the cosine schedule. With ground-truth boxes it gains $1.53$ pp $[0.74,2.32]$ over Fast on COCOA calibration images. The estimates change sign on historical \texttt{clean530} ($-0.12$ pp $[-1.27,1.03]$) and a 200-frame KINS training subset ($-1.76$ pp $[-3.96,0.38]$). Both intervals include zero, as do the 24-epoch intervals on these cohorts. Only 88 KINS targets are occluded. We have no full KINS evaluation of NoDistill. These comparisons leave the independent effect of distillation unresolved.

\input{tables/tab6_phased}

\subsection{From a text request to a mask}
\label{sec:phased}

Phase~D pairs visible and complete requests in two phrasings per R2SM photo (800 queries, 200 unique photos). We subtract each visible prediction from its paired complete prediction and average within photos. Within each preregistered comparison, decoders share each query's box, which may vary with wording. An independent scoring addendum unwrapped singleton run-length encoding (RLE) lists without changing the predictions.

On 150 occluded photos, the COCOA-Full teacher with Qwen3-VL boxes reaches $19.96\%$ hidden IoU (Table~\ref{tab:phased_main}). In preregistered comparisons it gains $2.46$ pp $[0.76,4.18]$ over \SDA{} and $19.62$ pp $[15.63,23.80]$ over SAM~2.1 with Qwen boxes. With Florence-2 boxes the gain over \SDA{} is $2.00$ pp $[-0.02,4.03]$, compatible with zero. Qwen with the teacher attains $50.00\%$ Strict Both $[12.50,87.50]$ on just seven eligible photos. Supplementary Tables~S3 and S6 give Strict Swing and the six post-hoc exploratory external contrasts.

{\interlinepenalty=10000
\paragraph{What does the comparison isolate?}
A change in wording can move the box. Even Qwen with SAM, which always returns a visible mask, can then yield a nonempty mask difference. Reusing the box for each query controls this variation across decoders, though localization errors can still limit both.\par}

%% file: tables/tab2_kins.tex
\begin{table*}[!t]
\centering
\caption{\textbf{Transfer and in-domain segmentation on KINS (7,517 frames).} Of 92,625 targets, 50,894 are occluded. The COCO detector gives 258,789 proposals, 71,424 matches and 6,911 strict pairs. The KINS detector gives 183,004 proposals, 76,061 matches and 7,595 strict pairs. The three-class AP covers 74,582 targets on 7,504 frames. AP$_A^{\mathrm{agn}}$ pools classes.}
\label{tab:kins_main}
\footnotesize
\setlength{\tabcolsep}{3.9pt}
\resizebox{\ifdim\width>\linewidth\linewidth\else\width\fi}{!}{%
\begin{tabular}{@{}lrrrrrrrrrrrr@{}}
\toprule
& \multicolumn{6}{c}{COCOA $\rightarrow$ KINS (COCO detector)} & \multicolumn{6}{c}{KINS $\rightarrow$ KINS (KINS detector)} \\
\cmidrule(lr){2-7}\cmidrule(l){8-13}
Method & Hid. & Dual & Cond.$\downarrow$ & Strict & AP$_A^{3\mathrm{cls}}$ & AP$_A^{\mathrm{agn}}$ & Vis. & Amod. & Hid. & Dual & Cond.$\downarrow$ & AP$_A^{7\mathrm{cls}}$ \\
\midrule
InstaOrderNet-o+hull & $3.59$ & $52.93$ & $79.33$ & $0.00^\dagger$ & $20.18$ & $25.25$ & $57.66$ & $55.74$ & $4.07$ & $56.70$ & $79.82$ & $22.75$ \\
PCNet-M (native order) & $6.57$ & $51.39$ & $71.39$ & $0.00^\dagger$ & $17.51$ & $22.29$ & $57.66$ & $54.82$ & $9.30$ & $56.24$ & $69.89$ & $18.95$ \\
PCNet-M & $3.84$ & $52.91$ & $82.06$ & $0.00^\dagger$ & $20.07$ & $25.04$ & $57.66$ & $55.78$ & $4.46$ & $56.72$ & $81.91$ & $22.44$ \\
SAM2 + PCNet-M (native order) & $6.57$ & $53.29$ & $74.17$ & $0.00^\dagger$ & $20.18$ & $25.81$ & $57.66$ & $56.88$ & $9.30$ & $57.27$ & $71.41$ & $23.07$ \\
SAM2-SDAmodal-1 & $10.64$ & $53.99$ & $64.27$ & $0.00^\dagger$ & $22.11$ & $29.15$ & $57.66$ & $58.02$ & $11.59$ & $57.84$ & $64.98$ & $24.47$ \\
SAM2-SDAmodal-2 & $10.89$ & $54.03$ & $63.81$ & $0.00^\dagger$ & $22.19$ & $29.29$ & $57.66$ & $58.12$ & $11.87$ & $57.89$ & $64.52$ & $24.59$ \\
SAM2-SDAmodal-8 & $11.11$ & $54.07$ & $63.40$ & $0.00^\dagger$ & $22.27$ & $29.47$ & $57.66$ & $58.21$ & $12.09$ & $57.94$ & $64.08$ & $24.68$ \\
\midrule
\SAMDual{} & $18.51$ & $52.93$ & $48.82$ & $60.31$ & $22.07$ & $30.77$ & $62.06$ & $64.40$ & $35.28$ & $63.23$ & $26.91$ & $31.28$ \\
\VisualOnly{} & $14.69$ & $54.73$ & $54.35$ & $68.95$ & $22.81$ & $30.67$ & $61.94$ & $64.00$ & $34.67$ & $62.97$ & $24.93$ & $30.73$ \\
\ScopeFact{} & $16.39$ & $55.03$ & $50.50$ & $77.83$ & $23.36$ & $31.48$ & $62.23$ & $64.48$ & $36.59$ & $63.36$ & $21.57$ & $31.63$ \\
\ScopeFactFast{} & $\mathbf{18.92}$ & $\mathbf{55.24}$ & $\mathbf{45.70}$ & $\mathbf{80.48}$ & $\mathbf{23.76}$ & $\mathbf{32.22}$ & $\mathbf{62.24}$ & $\mathbf{64.58}$ & $\mathbf{36.79}$ & $\mathbf{63.41}$ & $\mathbf{21.01}$ & $\mathbf{31.70}$ \\
\bottomrule
\end{tabular}%
}
\par\smallskip\begin{minipage}{\textwidth}\footnotesize
$^\dagger$Copying SAM forces a visible tie. Bold marks the best point estimate (\%). Supplementary Table~S11 reports contrasts and denominators.
\end{minipage}
\end{table*}

%% file: tables/tab3_ablations.tex
\begin{table*}[!t]
\centering
\caption{\textbf{Which cues and losses matter?} Diagnostics with ground-truth visible boxes. We pair photos after averaging three seeds (pp, 95\% CI). Both domains have 200 development photos (150 occluded). Confirmation uses 146 COCOA (106 occluded) and 160 KINS (120 occluded) photos. L0 combines SAM2 and \SDA{}.}
\label{tab:ablations_main}
\footnotesize
\setlength{\tabcolsep}{3pt}
\resizebox{\ifdim\width>\linewidth\linewidth\else\width\fi}{!}{%
\begin{tabular}{@{}lrrrr@{}}
\toprule
Contrast & COCOA dev Hidden & KINS dev Hidden & Confirm Hidden (COCOA/KINS) & KINS dev Cond.$\downarrow$ \\
\midrule
L1 (visual) $-$ L0 & $+2.12\,[0.95,\,3.36]$ & $+4.39\,[3.55,\,5.33]$ & $+2.92$ / $+3.46$ & $-5.95\,[-7.46,\,-4.56]$ \\
L2 (+ cues) $-$ L1 & $+0.86\,[-0.29,\,2.03]$ & $+3.71\,[2.91,\,4.57]$ & $+1.68$ / $+3.42$ & $-6.95\,[-9.07,\,-5.00]$ \\
L3 (+ occluder losses) $-$ L2 & $+0.30\,[-0.18,\,0.81]$ & $+0.52\,[0.17,\,0.91]$ & $+0.38$ / $+0.07$ & $-2.08\,[-3.12,\,-1.21]$ \\
L4a (+ NLL) $-$ L3 & $-0.11\,[-0.49,\,0.29]$ & $+0.47\,[0.14,\,0.83]$ & $+0.06$ / $+0.16$ & $+0.99\,[0.19,\,1.92]$ \\
\addlinespace[2pt]
L4b (nested) $-$ L4a & $-0.63\,[-1.30,\,0.00]$ & $-0.70\,[-1.17,\,-0.22]$ & $-0.18$ / $-0.68$ & $+2.14\,[1.22,\,3.11]$ \\
L5 (three-state) $-$ L4a & $-0.68\,[-1.47,\,0.08]$ & $-0.46\,[-0.83,\,-0.10]$ & $-0.14$ / $-0.87$ & $+2.12\,[1.42,\,2.92]$ \\
\addlinespace[2pt]
noDepth $-$ L4a & $+0.67\,[-0.06,\,1.42]$ & $-1.19\,[-1.58,\,-0.80]$ & $-0.04$ / $-0.97$ & $+1.82\,[1.16,\,2.52]$ \\
noDINO $-$ L4a & $-0.30\,[-0.96,\,0.35]$ & $-2.95\,[-3.62,\,-2.30]$ & $+0.45$ / $-1.72$ & $+5.49\,[4.11,\,6.92]$ \\
noContact $-$ L4a & $-0.46\,[-1.22,\,0.31]$ & $-0.81\,[-1.30,\,-0.34]$ & $-0.90$ / $-0.69$ & $+0.28\,[-0.78,\,1.34]$ \\
\bottomrule
\end{tabular}%
}
\end{table*}

%% file: tables/tab4_transfer.tex
\begin{table*}[!t]
\centering
\caption{\textbf{Replacing the generator without refitting.} Teacher with six \pix{} draws minus each comparator (pp, paired 95\% CI). VisualOnly uses the same prior, Mean the native six-draw mean and \ScopeFact{} its original \SDA{} prior. The COCOA sets share 200 images and both KINS settings share another 200. Clear denotes Clear False Extent.}
\label{tab:transfer_main}
\footnotesize
\setlength{\tabcolsep}{2pt}
\resizebox{\ifdim\width>\linewidth\linewidth\else\width\fi}{!}{%
\begin{tabular}{@{}llrrrrr@{}}
\toprule
Protocol & Comparator & Hidden & Amodal & Dual & Cond.$\downarrow$ & Clear$\downarrow$ \\
\midrule
COCOA & VisualOnly & $+1.21\,[0.85,1.57]$ & $+2.21\,[1.91,2.53]$ & $+1.02\,[0.85,1.21]$ & $+0.12\,[-1.29,1.52]$ & $-6.50\,[-7.42,-5.60]$ \\
COCOA & Mean & $+3.15\,[2.56,3.75]$ & $+1.77\,[1.27,2.33]$ & $+0.80\,[0.50,1.13]$ & $-0.56\,[-2.36,1.26]$ & $-3.51\,[-5.01,-2.17]$ \\
COCOA & \ScopeFact{} & $-3.47\,[-4.45,-2.47]$ & $-5.12\,[-5.91,-4.34]$ & $-2.96\,[-3.40,-2.53]$ & $-3.06\,[-5.54,-0.79]$ & $+19.18\,[16.06,22.04]$ \\
\addlinespace[2pt]
COCOA-cls & VisualOnly & $+2.41\,[1.33,3.40]$ & $+3.87\,[3.33,4.43]$ & $+1.84\,[1.49,2.19]$ & $+1.50\,[-0.72,3.86]$ & $-6.49\,[-7.67,-5.38]$ \\
COCOA-cls & Mean & $+6.87\,[5.32,8.50]$ & $+3.04\,[2.17,4.01]$ & $+1.32\,[0.72,1.94]$ & $+2.20\,[-0.25,4.92]$ & $-4.72\,[-6.24,-3.28]$ \\
COCOA-cls & \ScopeFact{} & $-6.39\,[-8.83,-3.98]$ & $-8.15\,[-9.62,-6.76]$ & $-4.61\,[-5.39,-3.87]$ & $-3.89\,[-7.53,-0.31]$ & $+14.92\,[12.15,17.65]$ \\
\addlinespace[2pt]
COCOA$\to$KINS & VisualOnly & $+1.09\,[0.93,1.25]$ & $+1.33\,[1.17,1.52]$ & $+1.12\,[1.01,1.24]$ & $-1.22\,[-1.82,-0.62]$ & $-3.22\,[-3.62,-2.85]$ \\
COCOA$\to$KINS & Mean & $+1.15\,[0.66,1.66]$ & $-2.79\,[-3.24,-2.34]$ & $-1.40\,[-1.63,-1.16]$ & $-9.05\,[-9.92,-8.21]$ & $+6.14\,[5.34,6.91]$ \\
COCOA$\to$KINS & \ScopeFact{} & $-2.78\,[-3.89,-1.63]$ & $-16.78\,[-17.99,-15.61]$ & $-8.86\,[-9.48,-8.27]$ & $-24.53\,[-27.25,-21.99]$ & $+44.76\,[42.50,46.94]$ \\
\addlinespace[2pt]
KINS$\to$KINS & VisualOnly & $+3.00\,[2.45,3.60]$ & $+2.04\,[1.78,2.31]$ & $+1.71\,[1.52,1.91]$ & $-2.67\,[-3.97,-1.29]$ & $-3.37\,[-4.17,-2.59]$ \\
KINS$\to$KINS & Mean & $+22.48\,[20.44,24.60]$ & $+20.44\,[19.43,21.48]$ & $+12.52\,[11.91,13.15]$ & $-13.81\,[-16.99,-10.88]$ & $-41.60\,[-43.42,-39.71]$ \\
KINS$\to$KINS & \ScopeFact{} & $-0.93\,[-1.40,-0.44]$ & $-0.71\,[-0.85,-0.56]$ & $-0.50\,[-0.61,-0.40]$ & $-0.96\,[-1.78,-0.23]$ & $+1.45\,[1.08,1.86]$ \\
\bottomrule
\end{tabular}%
}
\end{table*}

%% file: tables/tab5_efficiency.tex
\begin{table*}[!t]
\centering
\caption{\textbf{Cost and training controls.} A gives median ms on 30 training images with one box, multiple boxes or detection (RGB). KINS uses in-domain weights. B uses ground-truth visible boxes. See Supplementary Table~S7 for LUT equivalence.}
\label{tab:efficiency_main}
\footnotesize
\setlength{\tabcolsep}{2.1pt}
\resizebox{\ifdim\width>\linewidth\linewidth\else\width\fi}{!}{%
\begin{tabular}{@{}lrrrrrrrrrr@{}}
\toprule
\multicolumn{11}{@{}l}{\textit{A. Independent timings on training images}} \\
& & \multicolumn{3}{c}{COCOA, RTX 4090} & \multicolumn{3}{c}{KINS, RTX 4090} & \multicolumn{2}{c}{A800, one box} & \multicolumn{1}{c}{Peak MiB$^\dagger$} \\
\cmidrule(lr){3-5}\cmidrule(lr){6-8}\cmidrule(lr){9-10}
Method & Trainable M & One & Multi & RGB & One & Multi & RGB & COCOA & KINS & One / RGB \\
\midrule
\SAMDual{} & 4.22 & 50.71 & 44.07 & 146.53 & 40.72 & 60.05 & 206.22 & 25.83 & 35.92 & 389.76 / 832.90 \\
SDAmodal-8 & 0.00 & 305.79 & 1,459.28 & 7,385.43 & 331.61 & 2,408.11 & 6,596.44 & 306.44 & 334.22 & 3,586.10 / 4,189.79 \\
\ScopeFact{} & 0.85 & 508.93 & 2,081.11 & 9,665.84 & 592.73 & 3,204.97 & 9,060.01 & 475.91 & 596.23 & 4,137.67 / 6,327.74 \\
\pix{} (first draw) & 0.00 & 14,197.95 & 71,048.77 & 367,643.24 & 14,209.96 & 113,564.68 & 327,398.55 & 19,686.28 & 20,140.12 & 15,104.77 / 15,279.16 \\
\ScopeFactFast{} (indep.\ original) & 0.85 & 122.00 & 324.22 & 1,068.93 & 148.32 & 360.18 & 839.34 & 141.17 & 155.10 & 900.85 / 1,238.99 \\
\midrule
\multicolumn{11}{@{}l}{\textit{Paired LUT timings on training images}} \\
\ScopeFactFast{} (paired original) & 0.85 & 120.55 & 411.46 & 1,391.72 & 125.91 & 366.92 & 837.14 & 130.88 & 174.17 & 900.86 / 1,238.31 \\
\ScopeFactFast{} (paired \texttt{lookup\_v2}) & 0.85 & 98.66 & 307.22 & 1,134.66 & 100.80 & 305.78 & 731.64 & 113.53 & 123.69 & 900.86 / 1,238.31 \\
\bottomrule
\end{tabular}%
}
\par\smallskip\begin{minipage}{\textwidth}\footnotesize
$^\dagger$COCOA, RTX~4090. For Fast, only the COCOA single-box \texttt{lookup\_v2} median on this GPU is below 100~ms (P95 143.96~ms). Paired single-box speedups are $1.22\times$ on COCOA and $1.25\times$ on KINS (P95 103.73~ms).
\end{minipage}\par\smallskip
\setlength{\tabcolsep}{2pt}
\resizebox{\ifdim\width>\linewidth\linewidth\else\width\fi}{!}{%
\begin{tabular}{@{}lrrrrrrr@{}}
\toprule
\multicolumn{8}{@{}l}{\textit{B. Post-hoc NoDistill minus} \ScopeFactFast{} (pp)} \\
Cohort & Photos / occ. targets & Hidden (24 ep.) & Hidden (48 ep.) & Dual & Cond.$\downarrow$ & Clear ext.$\downarrow$ & Clear nonempty$\downarrow$ \\
\midrule
COCOA dev & 250 / 1,287 & $+0.20\,[-0.60,\,0.96]$ & $+1.53\,[0.74,\,2.32]$ & $-0.11$ / $+0.17$ & $+0.78$ / $+0.44$ & $-0.35$ / $-0.10$ & $-3.63$ / $-4.81$ \\
Historical clean530 & 530 / 394 & $-0.65\,[-1.71,\,0.39]$ & $-0.12\,[-1.27,\,1.03]$ & $-0.45$ / $-0.03$ & $+0.42$ / $+0.33$ & $+0.86$ / $-0.13$ & $-5.88$ / $-5.15$ \\
KINS train split & 200 / 88 & $-0.58\,[-2.63,\,1.50]$ & $-1.76\,[-3.96,\,0.38]$ & $-0.08$ / $-0.03$ & $-1.00$ / $-0.39$ & $+0.61$ / $+1.24$ & $+2.68$ / $0.00$ \\
\bottomrule
\end{tabular}%
}
\par\smallskip\begin{minipage}{\textwidth}\footnotesize
Hidden gives paired 95\% intervals. Other cells list 24/48 epochs. See Supplementary Table~S5 for all intervals.
\end{minipage}
\end{table*}

%% file: tables/tab6_phased.tex
\begin{table*}[!t]
\centering
\caption{\textbf{Box-free text requests (Phase D).} We score 800 queries on 150 occluded and 50 clear photos. Hidden uses 150 photos, strict both uses seven, and the other columns use 200. Entries are \% or paired differences in pp [95\% CI]. F (Florence-2) uses the phrase and scope from Q (Qwen3-VL). SF is the COCOA-Full teacher.}
\label{tab:phased_main}
\footnotesize\thinmuskip=1mu
\setlength{\tabcolsep}{1.5pt}
\resizebox{\ifdim\width>\linewidth\linewidth\else\width\fi}{!}{%
\begin{tabular}{@{}lrrrrrr@{}}
\toprule
Pipeline or contrast & Scope acc. & Hidden & Dual & Visible & Amodal & Strict Both \\
\midrule
Q + SAM2 & $97.25\,[95.88,98.50]$ & $0.34\,[0.12,0.61]$ & $64.69\,[59.61,69.51]$ & $67.46\,[62.11,72.52]$ & $61.92\,[56.85,66.83]$ & $0.00\,[0.00,0.00]$ \\
Q + SDAmodal & $97.25\,[95.88,98.50]$ & $17.50\,[13.96,21.22]$ & $67.03\,[61.99,71.86]$ & $67.43\,[62.10,72.49]$ & $66.63\,[61.54,71.53]$ & $7.14\,[0.00,25.00]$ \\
Q + \textsc{SF} & $97.25\,[95.88,98.50]$ & $19.96\,[16.00,24.10]$ & $67.47\,[62.43,72.28]$ & $67.47\,[62.12,72.54]$ & $67.46\,[62.36,72.37]$ & $50.00\,[12.50,87.50]$ \\
F + SDAmodal & $97.25\,[95.88,98.50]$ & $16.65\,[13.03,20.47]$ & $62.19\,[56.67,67.52]$ & $61.92\,[56.21,67.43]$ & $62.46\,[57.00,67.81]$ & $7.14\,[0.00,25.00]$ \\
F + \textsc{SF} & $97.25\,[95.88,98.50]$ & $18.65\,[14.54,22.99]$ & $62.29\,[56.84,67.62]$ & $61.46\,[55.80,66.92]$ & $63.12\,[57.63,68.49]$ & $21.43\,[0.00,50.00]$ \\
\midrule
\multicolumn{7}{@{}l}{\textit{External pipelines, descriptive reference}} \\
Open-World (native) & $0.00\,[0.00,0.00]$ & $3.04\,[2.19,4.02]$ & $42.28\,[37.36,47.37]$ & $39.55\,[34.59,44.65]$ & $45.01\,[39.78,50.37]$ & $0.00\,[0.00,0.00]$ \\
Open-World (fallback) & --- & $3.08\,[2.23,4.04]$ & $53.77\,[48.99,58.57]$ & $51.26\,[46.25,56.19]$ & $56.28\,[51.32,61.20]$ & $7.14\,[0.00,25.00]$ \\
Sa2VA-1B & $0.00\,[0.00,0.00]$ & $1.15\,[0.81,1.58]$ & $55.64\,[50.65,60.47]$ & $55.31\,[49.95,60.62]$ & $55.97\,[50.95,60.95]$ & $0.00\,[0.00,0.00]$ \\
\midrule
\multicolumn{7}{@{}l}{\textit{Preregistered, same localizer}} \\
Q: \textsc{SF} $-$ SDAmodal & $0.00\,[0.00,0.00]$ & $+2.46\,[0.76,4.18]$ & $+0.44\,[-0.35,1.10]$ & $+0.04\,[-0.96,0.91]$ & $+0.83\,[0.11,1.43]$ & $+42.86\,[10.00,78.57]$ \\
Q: \textsc{SF} $-$ SAM2 & $0.00\,[0.00,0.00]$ & $+19.62\,[15.63,23.80]$ & $+2.78\,[1.64,3.92]$ & $+0.01\,[-0.98,0.89]$ & $+5.54\,[3.94,7.31]$ & $+50.00\,[12.50,87.50]$ \\
F: \textsc{SF} $-$ SDAmodal & $0.00\,[0.00,0.00]$ & $+2.00\,[-0.02,4.03]$ & $+0.10\,[-0.78,0.75]$ & $-0.46\,[-1.50,0.43]$ & $+0.66\,[-0.17,1.25]$ & $+14.29\,[0.00,50.00]$ \\
\bottomrule
\end{tabular}%
}
\par\smallskip\begin{minipage}{\textwidth}\footnotesize\thinmuskip=1mu
Sa2VA-1B returned 800/800 mask tokens (761 nonempty) without the required scope label. The RLE addendum recovered 1,182/1,182 mappings.
\end{minipage}
\end{table*}

%% file: sections/05_limitations.tex
\section{Limitations}
\label{sec:limitations}

\paragraph{Overcompletion.}
Independent thresholds allow inconsistent masks. On \texttt{clean530}, $2.22\%$ of the student's raw visible pixels fall outside its amodal mask. On 136 clear targets its Clear False Extent exceeds \SAMDual{} by $1.48$ pp $[0.64,2.57]$. Pixels beyond the boundary band in components of at least four pixels account for $92.68\%$ of Fast's pooled false-hidden pixels and $92.95\%$ of \SAMDual{}'s. Each share uses that model's own errors (Supplementary Table~S4).

\paragraph{Image exposure.}
Task-training and official evaluation images have disjoint file hashes. The detector has COCO pretraining, and the released \SDA{} configuration names COCOA validation images. Upstream checkpoint membership remains uncertain. Earlier project work examined $471/1{,}323$ COCOA, $454/1{,}223$ COCOA-cls and $928/7{,}517$ KINS photos. Supplementary Table~S1 reports exclusions.

\paragraph{Uncertainty and scope.}
Photo-level intervals omit training-seed variation and possible dependence among nearby KINS frames. We make no multiplicity correction. On COCOA-cls, absolute AP bootstrap means exceed the teacher's COCOeval points by $1.92$--$1.94$ pp. At fixed within-class AP, missing sparse classes explain at most $1.104$ pp in expectation. The remainder is unresolved. We report paired AP intervals. We lack shared-proposal runs for several recent methods. Their published metrics use different prompts or averaging rules (Supplementary Table~S10). Text queries specify scope explicitly, leaving implicit requests and the student's text performance untested.

%% file: sections/06_conclusion.tex
\section{Conclusion}
\label{sec:conclusion}

Where an object ends and where it disappears behind another surface are separate decisions. ScopeFact-Amodal refines both boundaries, improving hidden IoU over a visual decoder given the same proposed shapes from either of two generators. In transfer from COCOA to KINS, the student improves on its teacher even when scoring removes the effect of predicted visibility. Its advantage depends on the task. On matched clear objects, the faster \SAMDual{} more often predicts no hidden region. Learning when to withhold a completion remains an open problem.

%% file: tables/s6_external.tex
\begin{table}[!ht]
\centering
\caption{\textbf{External text comparisons, post-hoc and exploratory.} Each contrast subtracts an external pipeline from the COCOA-Full teacher with Qwen (Q) or Florence (F) localization. Intervals are pointwise paired 95\% intervals in pp. Hidden uses 150 photos, Strict Both uses seven, and the remaining metrics use 200. The fallback changes masks only.}
\label{tab:s6_external}
\footnotesize\thinmuskip=1mu
\setlength{\tabcolsep}{1.5pt}
\resizebox{\ifdim\width>\linewidth\linewidth\else\width\fi}{!}{%
\begin{tabular}{@{}lrrrrrr@{}}
\toprule
Pipeline contrast & Scope acc. & Hidden & Dual & Visible & Amodal & Strict Both \\
\midrule
Q + \textsc{SF} $-$ Open-World (native) & $+97.25\,[95.88,98.50]$ & $+16.92\,[13.05,21.01]$ & $+25.19\,[20.38,30.19]$ & $+27.92\,[22.57,33.41]$ & $+22.46\,[17.55,27.55]$ & $+50.00\,[12.50,87.50]$ \\
Q + \textsc{SF} $-$ Sa2VA-1B & $+97.25\,[95.88,98.50]$ & $+18.80\,[14.76,22.99]$ & $+11.83\,[7.43,16.14]$ & $+12.16\,[6.99,17.22]$ & $+11.49\,[7.48,15.55]$ & $+50.00\,[12.50,87.50]$ \\
Q + \textsc{SF} $-$ Open-World (fallback) & --- & $+16.88\,[13.02,20.96]$ & $+13.70\,[9.78,17.73]$ & $+16.22\,[11.66,20.85]$ & $+11.19\,[7.27,15.14]$ & $+42.86\,[10.00,78.57]$ \\
F + \textsc{SF} $-$ Open-World (native) & $+97.25\,[95.88,98.50]$ & $+15.61\,[11.62,19.78]$ & $+20.01\,[14.69,25.34]$ & $+21.91\,[16.17,27.45]$ & $+18.11\,[12.62,23.70]$ & $+21.43\,[0.00,50.00]$ \\
F + \textsc{SF} $-$ Sa2VA-1B & $+97.25\,[95.88,98.50]$ & $+17.50\,[13.37,21.89]$ & $+6.65\,[1.17,12.05]$ & $+6.15\,[-0.05,12.31]$ & $+7.15\,[1.90,12.29]$ & $+21.43\,[0.00,50.00]$ \\
F + \textsc{SF} $-$ Open-World (fallback) & --- & $+15.57\,[11.56,19.72]$ & $+8.53\,[3.84,13.13]$ & $+10.21\,[5.13,15.22]$ & $+6.84\,[1.96,11.56]$ & $+14.29\,[-18.75,50.00]$ \\
\bottomrule
\end{tabular}%
}
\end{table}

%% file: tables/s7_lut.tex
\begin{table}[!ht]
\centering
\caption{\textbf{Held-out native mask equivalence.} Frame counts cover the entire export. KINS scoring excludes one frame. Device pairs compare original and LUT inference on the same proposals.}
\label{tab:s7_lut}
\footnotesize
\setlength{\tabcolsep}{3pt}
\resizebox{\ifdim\width>\linewidth\linewidth\else\width\fi}{!}{%
\begin{tabular}{@{}llrrrrrr@{}}
\toprule

Protocol & Device pair & RGB frames & Proposals & Changed frames & $\Delta V$ pixels & $\Delta A$ pixels & $\Delta H$ pixels \\
\midrule
\texttt{cocoa\_frozen\_coco} & A800$\to$A800 & 1,323 & 42,124 & 0 & 0 & 0 & 0 \\
\texttt{kins\_frozen\_coco} & A800$\to$A800 & 7,518 & 258,793 & 0 & 0 & 0 & 0 \\
\texttt{kins\_trained} & A800$\to$A800 & 7,518 & 183,004 & 0 & 0 & 0 & 0 \\
\bottomrule
\end{tabular}%
}
\par\smallskip\begin{minipage}{\textwidth}\footnotesize
All 483,921 held-out proposals agreed on A800$\to$A800. RTX~4090 agreement covers source-dev BF16 features and matched outputs on the 30 paired timing photos per cohort.
\end{minipage}\par\smallskip
\end{table}

%% file: tables/s8_visible.tex
\begin{table}[!ht]
\centering
\caption{\textbf{Visible AP on COCOA-cls.} The same 1,223 images and 80 classes as in the main comparison. We report COCOeval points and paired differences from \ScopeFact{} (pp, 95\% intervals). See Table~\ref{tab:s1_ap} for the absolute bootstrap bias.}
\label{tab:s8_visible}
\small
\begin{tabular}{@{}lrr@{}}
\toprule
Method & AP$_V$ & $\Delta$AP$_V$ [95\% CI] \\
\midrule
InstaOrderNet-o+hull & $49.41$ & $-0.60\,[-1.09,-0.02]$ \\
PCNet-M (native order) & $49.41$ & $-0.60\,[-1.09,-0.02]$ \\
PCNet-M & $49.41$ & $-0.60\,[-1.09,-0.02]$ \\
SAM2 + PCNet-M (native order) & $49.41$ & $-0.60\,[-1.09,-0.02]$ \\
\pix{} (first draw) & $49.41$ & $-0.60\,[-1.09,-0.02]$ \\
\pix{}-6-mean & $49.41$ & $-0.60\,[-1.09,-0.02]$ \\
SAM2-SDAmodal-1 & $49.41$ & $-0.60\,[-1.09,-0.02]$ \\
SAM2-SDAmodal-2 & $49.41$ & $-0.60\,[-1.09,-0.02]$ \\
SAM2-SDAmodal-8 & $49.41$ & $-0.60\,[-1.09,-0.02]$ \\
\SAMDual{} & $48.77$ & $-1.23\,[-2.03,-0.37]$ \\
\VisualOnly{} & $49.58$ & $-0.42\,[-0.90,0.09]$ \\
\ScopeFactFast{} & $49.56$ & $-0.45\,[-0.89,-0.02]$ \\
\ScopeFact{} & $50.01$ & --- \\
\bottomrule
\end{tabular}
\end{table}

\noindent\textbf{Paired mask comparisons.} Differences use the intersection of eligible targets for each contrast. All intervals here are pointwise 95\% intervals.
\par \textbf{COCOA, \ScopeFact{} minus comparator (pp).} Against \SAMDual{}, Hidden $+1.65\,[1.31,1.98]$, Dual $+0.55\,[0.45,0.65]$, Cond. $-5.19\,[-6.19,-4.16]$ and strict reversal $+15.50\,[10.46,20.80]$. Hidden differences are $+2.65\,[2.41,2.89]$ against SAM2-SDAmodal-8 and $+0.41\,[0.27,0.56]$ against \VisualOnly{}. Against \ScopeFactFast{}, Hidden changes by $+0.12\,[-0.15,0.38]$.
\par\textbf{COCOA-cls, \ScopeFact{} minus comparator (pp).} Against \SAMDual{}, Hidden $+3.73\,[2.73,4.71]$, Dual $+0.85\,[0.63,1.06]$, Cond. $-5.52\,[-7.06,-3.97]$ and strict reversal $+15.67\,[8.96,22.58]$. Hidden differences are $+4.85\,[4.24,5.45]$ against SAM2-SDAmodal-8 and $+0.60\,[0.20,0.97]$ against \VisualOnly{}.

%% file: tables/s9_features.tex
\section{Reproducing the teacher and student}
\label{sec:feature_specs}

\begin{table}[!ht]
\centering
\caption{\textbf{Inputs to the residual decoder.} Channel indices refer to a zero-based $15\times256\times256$ tensor. The frozen SAM feature pyramid enters separately. Both models use the same decoder architecture with separate weights.}
\label{tab:s9_features}
\small
\renewcommand{\arraystretch}{1.22}
\setlength{\tabcolsep}{5pt}
\begin{tabular}{@{}llcp{0.55\linewidth}l@{}}
\toprule
Group & Indices & Count & Teacher maps, in index order & Fast \\
\midrule
Anchors & $0,1,13,14$ & 4 & Scaled SAM logit $\ell/12$, prior $g$, signed distance $D$, visibility $s$ & $g=0$ \\
Depth & $2$--$4$ & 3 & Centered depth $z$, gradient magnitude, rank & Same \\
Appearance & $5$--$8$ & 4 & Maximum and mean prototype similarity, boundary distance in feature space, similarity to one pooled prototype & Same \\
Contact & $9$--$12$ & 4 & Target and neighbor scores, then their signed distances & All zero \\
\bottomrule
\end{tabular}
\end{table}

\paragraph{Region and coordinates.}
Write the input box as $(l,t,r,b)$ with exclusive upper endpoints. For the SAM prompt we subtract one from $r,b$. Let $M$ be the positive support of the SAM logit after bilinear interpolation to image resolution. For the region of interest (ROI) we use the original coordinates, $w=r-l+1$, $h=b-t+1$, center $c=((l+r)/2,(t+b)/2)$ and
\[
    L=\max\{\sqrt{3wh},1.1w,1.1h\}+2.
\]
Start with the half-open rectangle $[\lfloor c-0.55L\rfloor,\lceil c+0.55L\rceil+1)$, enlarge it to contain $M$ and clip it to the image. Resample to $256\times256$ using bilinear interpolation for continuous maps and nearest neighbors for masks. For a binary map $B$ let $\mathcal{D}(B)$ be the distance to the complement minus the distance to $B$, divided by $0.2\cdot256$ and clipped to $[-1,1]$. We use the OpenCV $3\times3$ Euclidean distance approximation, returning $-1$ for empty and $+1$ for full maps.

\paragraph{Anchors and depth.}
Clip the sampled SAM logit $\ell$ to $[-16,16]$ and set $s=\sigma(\ell)$, $D=\mathcal D(\ell>0)$. For $g$, draw eight pairs of latent and diffusion noise samples, using diffusion step 181 and the first eight hex digits of the object ID digest (SHA-256) as the seed. Average the eight \SDA{} foreground probabilities after the nonlinear head, projection to image coordinates and ROI sampling. For relative inverse depth $d$ from Depth Anything V2 Base, let $d_R$ be the ROI samples and $m$ the median of $d$ on $M$ (median of $d_R$ if $M$ is empty). The depth channels are
\[
    z=\operatorname{clip}_{[-3,3]}\!\left(\frac{d_R-m}{\max(10^{-5},Q_{.95}(d_R)-Q_{.05}(d_R))}\right),
    \qquad \|\nabla_{\rm Sobel}z\|_2,\qquad
    \frac{\operatorname{rank}(d_R)-0.5}{256^2}.
\]
Use $3\times3$ Sobel filters scaled by $1/4$ and one-based ranks with ties averaged.

\paragraph{Appearance.}
Resize the full image to a long side of 896 pixels, rounding each dimension to the nearest multiple of 14. Normalize DINOv2 Base patch tokens to unit vectors $x_i$. Use the fraction $u_i$ of each patch covered by $M$ as its weight. Select patches with $u_i\geq0.5$, falling back to all maximizers of $u_i$. An empty $M$ gives four zero maps. Fit up to four centers $c_j$ by weighted cosine $k$-means++, capped by the number of distinct selected vectors. Seed the generator with the first four bytes of the object ID's SHA-256 digest in little-endian order. Sample the first center by $u_i$ and subsequent centers proportionally to $u_i\max(10^{-10},1-\max_j x_i^\top c_j)$, ignoring vectors at squared distance $\leq10^{-9}$ from any center. Stop seeding if no eligible vector remains. Alternate maximum cosine assignment and normalized weighted means for up to 12 iterations, retaining centers of empty clusters. For $k$ fitted centers, the four appearance maps are
\[
    \max_j x_i^\top c_j,\qquad \frac{1}{k}\sum_j x_i^\top c_j,\qquad
    1-x_i^\top x_{b(i)},\qquad x_i^\top\bar c.
\]
Here $b(i)$ is the nearest selected boundary patch (inner rim from $3\times3$ erosion), and $\bar c$ is the normalized weighted mean of all selected vectors. Interpolate all four maps to the ROI grid.

\paragraph{Contact.}
Use Mask R-CNN ResNet-50 FPN v2 with a score threshold of $0.5$ and binarize masks at $0.5$. On the ROI grid, assign a nonempty detection $B$ to the target group if its IoU with resampled $M$ is at least $0.30$ or if $M$ covers at least $65\%$ of $B$. Of the remaining detections, keep as neighbors those intersecting $|D|<0.6$. Take the maximum score per pixel in each group, defaulting to zero. Apply the signed distance transform to each positive score support.

\clearpage
\subsection*{Decoding and optimization}
\paragraph{Feature pyramid.}
For SAM grids sampled at side lengths $128,64,32$, respectively, multiply the $C$-channel features by a fixed $C\times16$ matrix of independent $\mathcal{N}(0,1/C)$ entries (NumPy seeds 28031, 28032, 28033) before bilinear ROI sampling. At side lengths $32,64,128,256$, average-pool the dense inputs by factors $8,4,2,1$. Project the eleven cues with a $3\times3$ convolution. Concatenate the result with the anchors, the matching SAM projection where available and the preceding stage after a $1\times1$ projection and bilinear upsampling. The fusion convolutions have square kernels with side lengths $3,3,3,1$, respectively, and output widths $96,80,64,32$. The four stages then apply $1,2,2,2$ residual blocks, each with two $3\times3$ convolutions. The inner width equals the stage width except at the final stage, where it is 96. These convolutions use eight-group normalization and SiLU, with the second activation in each block applied after addition. The final $1\times1$ linear convolution initializes all three residual maps to zero.

\paragraph{Supervised objective.}
Let $Y_A,Y_V$ be the training masks from Sec.~\ref{sec:s1_impl} and $Y_H=Y_A(1-Y_V)$. Let $E$ be the union of the two morphological gradients (dilation minus erosion of $Y_A$ and $Y_V$, each with a $7\times7$ square). Define $w=(1+E)(1+Y_H)$ and $\langle f\rangle_w=\sum wf/\sum w$ over the batch and all pixels. For $q=(p_Ap_V,p_A(1-p_V),1-p_A)$ let $q_y$ select the state indicated by the training masks. We use
\begin{align*}
    \mathcal L_{\rm mask}
    &= \mathbb E_{\rm targets}\sum_{j\in\{V,A,H\}}
        \left[\operatorname{BCE}(p_j,Y_j)+1-
        \frac{2\sum p_jY_j+1}{\sum(p_j+Y_j)+1}\right],
    &\mathcal L_q&=-\langle\log q_y\rangle_w .
\end{align*}
BCE averages over pixels. We clip its probabilities to $[10^{-6},1-10^{-6}]$ and floor $q_y$ at $10^{-6}$ for the logarithm.

\paragraph{Occluder supervision.}
A $1\times1$ head on the $64\times64$ projected cues produces a logit $f$, upsampled to $256\times256$. Let $U$ be the union of the raw visible masks of annotated occluders. The positive set is $F=(U\cup Y_H)\setminus Y_V$. The known set $K$ spans the whole ROI for a clear target and $F\cup Y_V$ otherwise. Per target, add the mean of $\operatorname{softplus}(-f)$ on $F$ to the mean of $\operatorname{softplus}(f)$ on $K\setminus F$, then average over targets for $\mathcal L_{\rm occ}$. On pixels outside $K$ with neighbor score $>0.5$ and $|z|>0.25$, $\mathcal L_{\rm ord}$ averages binary cross-entropy between $\sigma(f)$ and $[z>0]$ across the batch. An empty support contributes zero.

\paragraph{Teacher and student.}
For each stage $k$, average-pool its output to $32\times32$ and divide each channel vector by its Euclidean norm (minimum $10^{-6}$) to obtain $R_k$. With $T$ and $S$ indexing the frozen teacher and student during distillation, the respective training objectives are
\begin{align*}
    \mathcal L_T &= \mathcal L_{\rm mask}+0.45\mathcal L_q+0.15\mathcal L_{\rm occ}+0.025\mathcal L_{\rm ord},\\
    \mathcal L_S &= \mathcal L_{\rm mask}+0.45\mathcal L_q+0.15\mathcal L_{\rm occ}
    +\langle \mathrm{KL}(q_T\Vert q_S)\rangle_w+
    \frac{0.1}{4}\sum_{k=1}^4\mathbb E_{\rm targets,locations}\|R_{S,k}-R_{T,k}\|_2^2 .
\end{align*}
Floor probabilities at $10^{-7}$ inside the KL logarithms. Student contact maps are zero, so weak ordering has empty support. The NoDistill controls use the first three terms of $\mathcal L_S$ and random initialization.

\paragraph{Fit, calibrate and deploy.}
Once the architecture is fixed, repeat the following procedure for each source domain.
\begin{enumerate}
\setlength{\itemsep}{1pt}
\item \textbf{Fit.} Train the development teacher and freeze its exponential moving average. Copy those weights into the development student and fit the student on the same images.
\item \textbf{Calibrate.} Use ground-truth visible boxes from held-out training images. Select thresholds for each model separately as in Sec.~\ref{sec:s1_impl}. Resolve ties within $10^{-10}$ points by Euclidean proximity to $(0.5,0.5)$, then by smaller $\tau_A$ and finally smaller $\tau_V$.
\item \textbf{Refit.} Train a fresh teacher on all training images. Use this full teacher to initialize and supervise the full student. Retain the development thresholds for each model.
\item \textbf{Deploy.} For each box, request only the inputs for the chosen decoder in Table~\ref{tab:s9_features} and the SAM pyramid. Bilinearly resize the output probabilities to the ROI, threshold $p_V\geq\tau_V$ and $p_A\geq\tau_A$, set pixels outside the ROI to zero and return $V$, $A$ and $A\setminus V$.
\end{enumerate}

%% file: tables/s10_protocols.tex
\section{How prompt and scoring choices affect comparisons}
\label{sec:protocols}

Table~\ref{tab:s10_protocols} separates two decisions that affect hidden-region scores. Who supplies the target's visible mask? Which objects contribute to the average? Even when two methods process the same images, these choices can change the task.

% Protocol sources in row order
% https://arxiv.org/abs/2210.06323 Sec. 3, Eq. 5, Sec. 4.1 and Tables 1--2.
% https://openaccess.thecvf.com/content/ICCV2023/papers/Gao_Coarse-to-Fine_Amodal_Segmentation_with_Shape_Prior_ICCV_2023_paper.pdf
% Fig. 2, Secs. 3.1--3.4, image protocol in Sec. 4 and Table 1. Table 4 is a separate upper bound.
% https://openaccess.thecvf.com/content/ACCV2024/papers/Tran_Amodal_Instance_Segmentation_with_Diffusion_Shape_Prior_Estimation_ACCV_2024_paper.pdf
% Sec. 3, Figs. 1--3, Eq. 1 and Sec. 4.1.
% https://openaccess.thecvf.com/content/CVPR2025/papers/Tai_Segment_Anything_Even_Occluded_CVPR_2025_paper.pdf
% Secs. 3.1, 4.1--4.2, Eq. 6, Table 2 (in-domain setup).
% https://openaccess.thecvf.com/content/CVPR2025/papers/Liu_Towards_Efficient_Foundation_Model_for_Zero-shot_Amodal_Segmentation_CVPR_2025_paper.pdf
% Secs. 3.2--3.3 and 4.1--4.2, Table 2. The pix2gestalt dataset provides training pairs.
% https://doi.org/10.1007/978-3-032-37531-5_35 abstract (input, depth, routing, output).
% https://github.com/lipenghuai/HIDA/blob/main/engine.py lines 83--92 (target and losses).
% https://github.com/lipenghuai/HIDA/blob/main/test.py lines 20--29, 99--103, 140--171 (metrics).
% https://arxiv.org/html/2612.01731v1 Secs. 4.1--4.5, 5.1 and Table 1 (full model).
\begin{table}[!ht]
\centering
\caption{\textbf{Image-based amodal segmentation protocols.} Each row describes one setup and lists the target input alongside RGB. $V$, $A$ and $H$ denote the visible, amodal and hidden masks. AP and AR denote average precision and recall.}
\label{tab:s10_protocols}
\smallskip
\small
\setlength{\tabcolsep}{3pt}
\newcommand{\protocolcell}[2]{\parbox[t]{#1\linewidth}{\raggedright\strut #2\strut}}
\newcommand{\sourcecell}[1]{\protocolcell{.151}{#1}}
\newcommand{\inputcell}[1]{\protocolcell{.153}{#1}}
\newcommand{\traincell}[1]{\protocolcell{.188}{#1}}
\newcommand{\infercell}[1]{\protocolcell{.215}{#1}}
\newcommand{\scorecell}[1]{\protocolcell{.235}{#1}}
\begin{tabular}{@{}lllll@{}}
\toprule
\textbf{Method} & \textbf{Target input} & \textbf{Supervision} & \textbf{Inference} & \textbf{Evaluation} \\
\midrule
\sourcecell{AISFormer~\cite{tran2022aisformer}} &
\inputcell{Detector regions} &
\traincell{Instance masks from each training split} &
\infercell{Transformer queries predict $V$, $A$, $H$ and the occluder} &
\scorecell{AP and AR with the model's own detector} \\
\addlinespace[4pt]
\sourcecell{C2F-Seg~\cite{gao2023c2fseg}} &
\inputcell{Detected box and visible mask} &
\traincell{Amodal masks with auxiliary visibility loss} &
\infercell{Transformer fills shape tokens, then a CNN refines $A$} &
\scorecell{AP and AR, plus full and occluded IoU on detected objects} \\
\addlinespace[4pt]
\sourcecell{AISDiff~\cite{tran2024aisdiff}} &
\inputcell{Faster R-CNN regions} &
\traincell{Detection, class and mask labels} &
\infercell{$V$, class and occluder guide a diffusion prior for $A$} &
\scorecell{AP and AR with jointly trained detection and mask heads} \\
\addlinespace[4pt]
\sourcecell{SAMEO~\cite{tai2025sameo}} &
\inputcell{Boxes from a front-end detector} &
\traincell{Amodal masks from each training split} &
\infercell{EfficientSAM decoder predicts $A$ and mask quality} &
\scorecell{Class-agnostic AP and AR after adjusting detection scores by predicted IoU} \\
\addlinespace[4pt]
\sourcecell{SAMBA~\cite{liu2025samba}} &
\inputcell{Visible box} &
\traincell{Synthetic $V$ and $A$ from the \pix{} dataset} &
\infercell{SAM decoders fuse visible and amodal features to predict $A$} &
\scorecell{Mean amodal IoU on box prompts without target fine-tuning} \\
\addlinespace[4pt]
\sourcecell{HIDA~\cite{li2026hida}} &
\inputcell{Visible box} &
\traincell{Whole-object mask loss} &
\infercell{Depth guides cropping, then a transformer predicts $A$} &
\scorecell{Mean mask IoU and Dice in the authors' \href{https://github.com/lipenghuai/HIDA}{evaluation code}} \\
\addlinespace[4pt]
\sourcecell{GEODE~\cite{chen2026geode}} &
\inputcell{Visible mask} &
\traincell{Synthetic pairs, then COCO-A boundary and mask labels} &
\infercell{Diffusion proposes a shape, then a boundary map guides decoding of $A$} &
\scorecell{Pooled amodal and invisible IoU using supplied visibility} \\
\midrule
\sourcecell{\ScopeFact{}} &
\inputcell{Shared detections} &
\traincell{Mask and occlusion labels} &
\infercell{Diffusion prior and local cues refine $V$ and $A$} &
\scorecell{Mean per-target IoU with zeros for misses, plus mask AP} \\
\addlinespace[4pt]
\sourcecell{\ScopeFactFast{}} &
\inputcell{Same boxes} &
\traincell{Labels and teacher targets} &
\infercell{SAM, depth and appearance refine $V$ and $A$ without diffusion} &
\scorecell{Same protocol as \ScopeFact{}} \\
\bottomrule
\end{tabular}
\end{table}

\paragraph{Whose visibility enters the score?}
GEODE~\cite{chen2026geode} computes its predicted invisible region by subtracting the supplied visible mask from its amodal prediction. It sums intersections and unions before dividing, giving larger unions more weight. Our hidden IoU uses $P_A\setminus P_V$ and gives each occluded target equal weight. Changing only $P_V$ can therefore change our score. The diagnostic with $P_A\setminus G_V$ holds visibility fixed for scoring but retains the per-target average.

\paragraph{What a shared box controls.}
Several of these methods accept boxes. A direct comparison would also require the same proposal list, a fixed scoring rule and a declared source of $P_V$ for methods that return only $A$. We have no such runs for the external methods in Table~\ref{tab:s10_protocols}.

%% file: tables/s11_tradeoff.tex
\section{Choosing a decoder on KINS}
\label{sec:tradeoff}
\noindent Both models in Table~\ref{tab:s11_tradeoff} train on COCOA and receive the same COCO proposals. Both revise the visible mask, so the tie forced by copying SAM does not apply. The decoder architectures, training losses, resolutions and learning rates differ (Sec.~\ref{sec:s1_impl}).

\begin{table}[!ht]
\centering
\caption{\textbf{Two diffusion-free decoders on COCOA$\to$KINS.} Scores are percentages. We subtract unrounded estimates before rounding the difference to two decimal places. These are descriptive differences without direct paired intervals. $n$ counts eligible objects, or ground-truth instances for AP. Separate counts are in the order Fast / \SAMDual{}.}
\label{tab:s11_tradeoff}
\small
\setlength{\tabcolsep}{6pt}
\begin{tabular}{@{}lrrrr@{}}
\toprule
Endpoint & $n$ & \ScopeFactFast{} & \SAMDual{} & Difference (pp) \\
\midrule
Visible IoU & 92,625 & $54.73$ & $52.16$ & $+2.56$ \\
Amodal IoU & 92,625 & $55.76$ & $53.69$ & $+2.07$ \\
Hidden IoU & 50,894 & $18.92$ & $18.51$ & $+0.41$ \\
Dual IoU & 92,625 & $55.24$ & $52.93$ & $+2.32$ \\
Conditional Exposure $\downarrow$ & 35,554 / 35,823 & $45.70$ & $48.82$ & $-3.12$ \\
Strict Reversal & 6,911 & $80.48$ & $60.31$ & $+20.17$ \\
\midrule
Amodal AP (three classes) & 74,582 & $23.76$ & $22.07$ & $+1.69$ \\
Amodal AP (class-agnostic) & 92,625 & $32.22$ & $30.77$ & $+1.45$ \\
\midrule
Hidden IoU with fixed $G_V$ & 50,894 & $29.44$ & $29.76$ & $-0.32$ \\
Hidden recall & 50,894 & $24.19$ & $28.31$ & $-4.12$ \\
Clear, any predicted hidden area $\downarrow$ & 35,332 & $23.68$ & $15.04$ & $+8.63$ \\
Clear False Extent $\downarrow$ & 35,332 & $4.41$ & $4.11$ & $+0.30$ \\
\bottomrule
\end{tabular}
\end{table}

\paragraph{Where the rankings change.}
With the predicted visible mask, Fast leads on hidden IoU. Substituting the annotation $G_V$ at scoring reverses this small difference. \SAMDual{} recovers a larger fraction of the annotated hidden region. It also adds a hidden region to fewer matched clear objects. Conditional Exposure averages only over objects where that method covers some hidden ground truth. Its two means describe different populations. Neither this contrast nor the empty-mask counts below isolate a cause.

\paragraph{Empty visible masks.}
On 7,518 exported frames, Fast and \SAMDual{} return empty visible masks on 3 and 193 of 258,793 proposals, respectively. Scoring covers 258,789 proposals on 7,517 frames. These export counts include unmatched proposals.

\paragraph{Comparisons with the teacher.}
\emph{Paired differences (pp, pointwise 95\% CI).} With COCOA training, \ScopeFactFast{} minus \ScopeFact{} gives Hidden $+2.54\,[2.40,\,2.67]$, Dual $+0.21\,[0.19,\,0.23]$, Cond. $-4.82\,[-5.12,\,-4.53]$, strict reversal $+2.65\,[1.80,\,3.49]$, three-class AP$_A$ $+0.39\,[0.32,\,0.49]$ and class-agnostic AP$_A$ $+0.75\,[0.66,\,0.85]$. \ScopeFact{} minus \VisualOnly{} gives Hidden $+1.70\,[1.65,\,1.75]$.
With KINS training, \ScopeFactFast{} minus \ScopeFact{} gives Hidden $+0.20\,[0.14,\,0.26]$ and strict reversal $-1.05\,[-1.44,\,-0.68]$ (95.09\% versus 96.14\%). \ScopeFact{} minus \SAMDual{} gives Hidden $+1.31\,[1.19,\,1.43]$. \ScopeFact{} minus \VisualOnly{} gives Hidden $+1.92\,[1.84,\,2.01]$.

\paragraph{Does changing the generator change the gain?}
For each fixed subset, we take the teacher's hidden IoU gain over the visual decoder using \pix{} and subtract its gain using \SDA{}. In order of the four protocols in the main transfer table, the paired differences of differences (pp, pointwise 95\% intervals) are COCOA $+0.67\,[0.29,1.06]$ (1,198 objects), COCOA-cls $+1.80\,[0.55,3.04]$ (287 objects), COCOA$\to$KINS $-0.83\,[-1.16,-0.50]$ (1,275 objects), and KINS$\to$KINS $+1.00\,[0.53,1.49]$ (1,275 objects). The gain shrinks on transfer to KINS even though it remains positive with either prior.